\documentclass[10pt,twocolumn,letterpaper]{article}

\newif\ifpreprint
\preprinttrue
\ifpreprint
\usepackage[pagenumbers]{cvpr}
\else
\usepackage[review]{cvpr}
\fi

\usepackage{array}
\usepackage{float}
\usepackage{tabularx}

\usepackage{tikz}
\usepackage{stfloats}
\usepackage{afterpage}
\usetikzlibrary{arrows.meta,positioning,decorations.pathreplacing}
\usepackage{siunitx}
\usepackage{booktabs}
\usepackage{tabularx}
\usepackage{array}

\colorlet{paperElectrical}{blue!15}
\colorlet{paperActivation}{orange!22}
\colorlet{paperMechanics}{red!17}
\colorlet{paperCirculation}{violet!17}
\colorlet{paperState}{gray!18}
\colorlet{paperFlow}{cyan!20}
\colorlet{paperImaging}{green!20}

\newcommand{\paperArrowText}{\fontsize{8}{9.5}\selectfont}

\definecolor{cvprblue}{rgb}{0.21,0.49,0.74}
\definecolor{figgrey}{HTML}{EFEFEF}
\newcommand{\figbox}[2]{\begin{tikzpicture}\node[fill=figgrey,rounded corners=4.3pt,inner sep=4pt]{\includegraphics[width=\dimexpr#1-8pt\relax]{#2}};\end{tikzpicture}}
\newcommand{\figcards}[6]{\begingroup\pgfmathsetmacro\figu{(#1-8pt)/#3}\pgfmathsetmacro\figsc{\figu/1.00375}%
\begin{tikzpicture}[x=\figu pt,y=-\figu pt]%
\foreach \fl/\ft/\fr/\fb in {#6}{\fill[figgrey,rounded corners=4.3pt] (\fl,\ft) rectangle (\fr,\fb);}%
\foreach \fl/\ft/\fr/\fb/\fx/\fy in {#5}{\pgfmathsetmacro\ftb{#4-\fb}\pgfmathsetmacro\ftr{#3-\fr}%
\node[anchor=north west,inner sep=0pt,outer sep=0pt] at (\fx,\fy) {\includegraphics[scale=\figsc,trim={\fl} {\ftb} {\ftr} {\ft},clip]{#2}};}%
\end{tikzpicture}\endgroup}
\ifpreprint
\usepackage{capt-of}
\usetikzlibrary{fit,backgrounds}
\definecolor{boxgrey}{HTML}{D9D9D9}
\newsavebox{\figgroupbox}
\newlength{\groupw}
\newlength{\cardw}
\newlength{\groupextra}
\newsavebox{\distboxa}
\newsavebox{\distboxb}
\newcommand{\figgroup}[2]{\sbox{\figgroupbox}{\begin{minipage}{\cardw}\centering{\sffamily\footnotesize #1}\par\vspace{2pt}#2\end{minipage}}%
\begin{tikzpicture}\node[fill=figgrey,rounded corners=5pt,inner sep=4pt]{\usebox{\figgroupbox}};\end{tikzpicture}}
\fi
\usepackage[pagebackref,breaklinks,colorlinks,allcolors=cvprblue]{hyperref}
\ifpreprint\usepackage{orcidlink}\fi

\def\confName{CVPR}
\def\confYear{2027}

\title{Physics-Based Multimodal Cardiac Image Synthesis}

\ifpreprint
\author{Elias Stenhede\textsuperscript{1,2}\,\orcidlink{0009-0005-2654-4553}\quad
Eirik Fagerbakke\textsuperscript{1,2}\,\orcidlink{0009-0006-0839-4173}\quad
Joanna Sulkowska\textsuperscript{1,2}\,\orcidlink{0000-0001-7813-3143}\quad
Arian Ranjbar\textsuperscript{1,2}\,\orcidlink{0000-0002-0422-2255}\\[4pt]
\textsuperscript{1}Akershus University Hospital, Norway\qquad
\textsuperscript{2}University of Oslo, Norway\\[-16pt]} %
\else
\author{Anonymous}
\fi

\begin{document}
\setbox0\hbox{\includegraphics{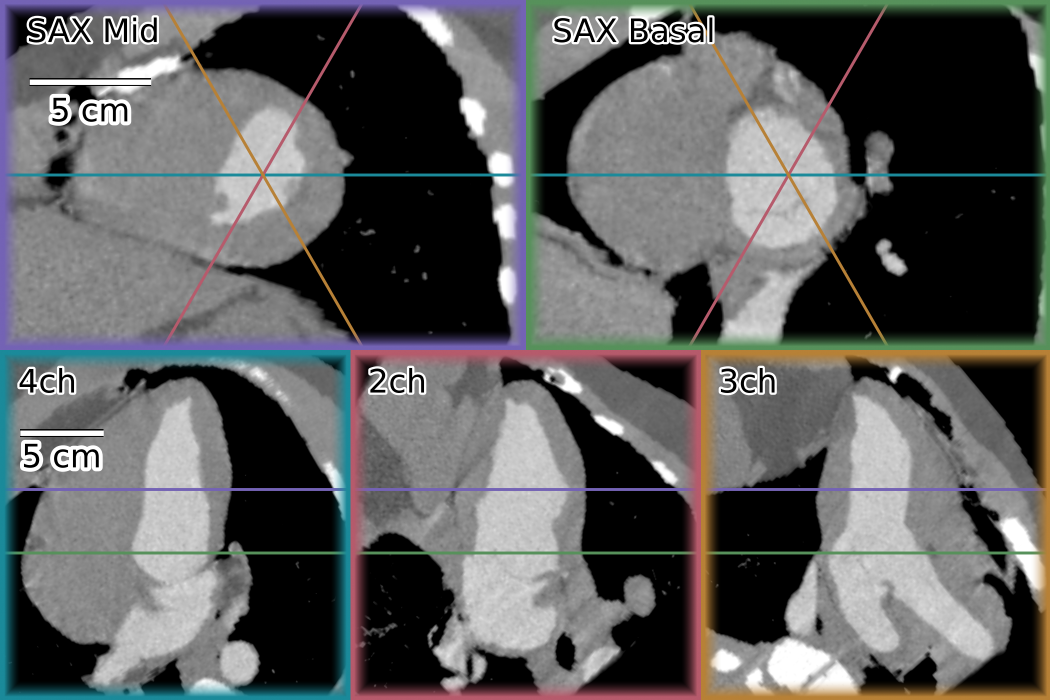}}%
\setbox0\hbox{\includegraphics{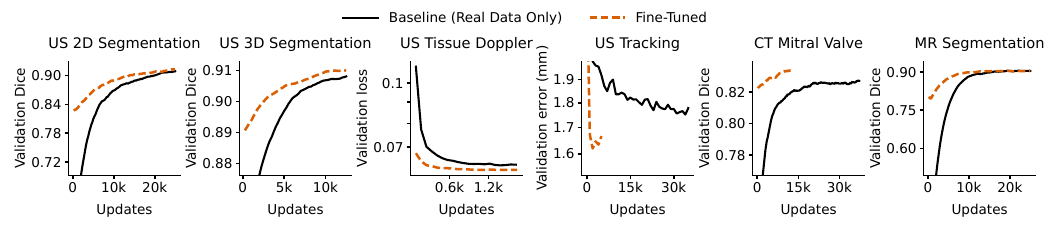}}%
\setbox0\hbox{\includegraphics{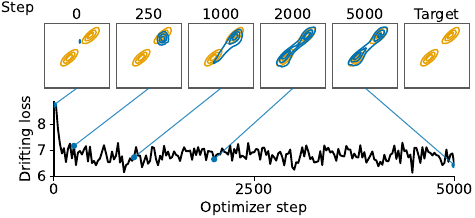}}%
\setbox0\hbox{\includegraphics{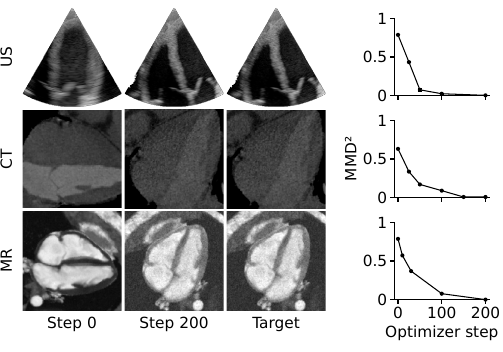}}%
\setbox0\hbox{\includegraphics{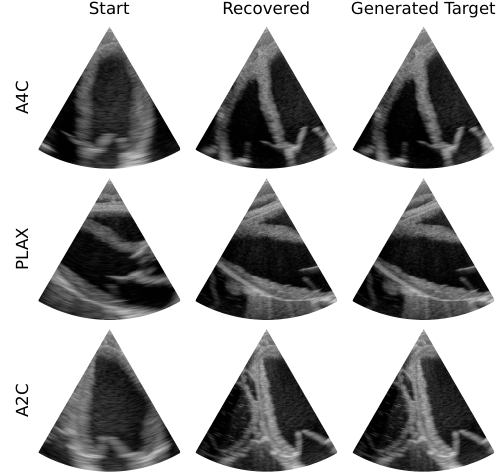}}%
\setbox0\hbox{\includegraphics{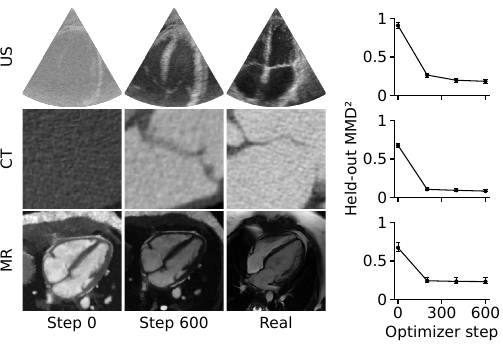}}%
\setbox0\hbox{\includegraphics{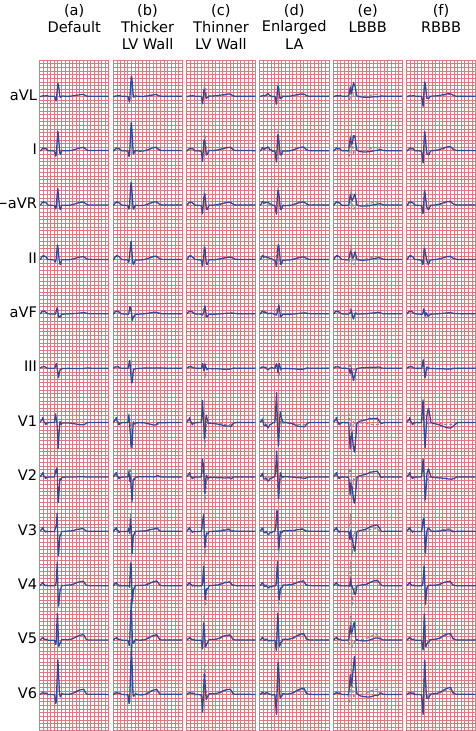}}%
\setbox0\hbox{\includegraphics{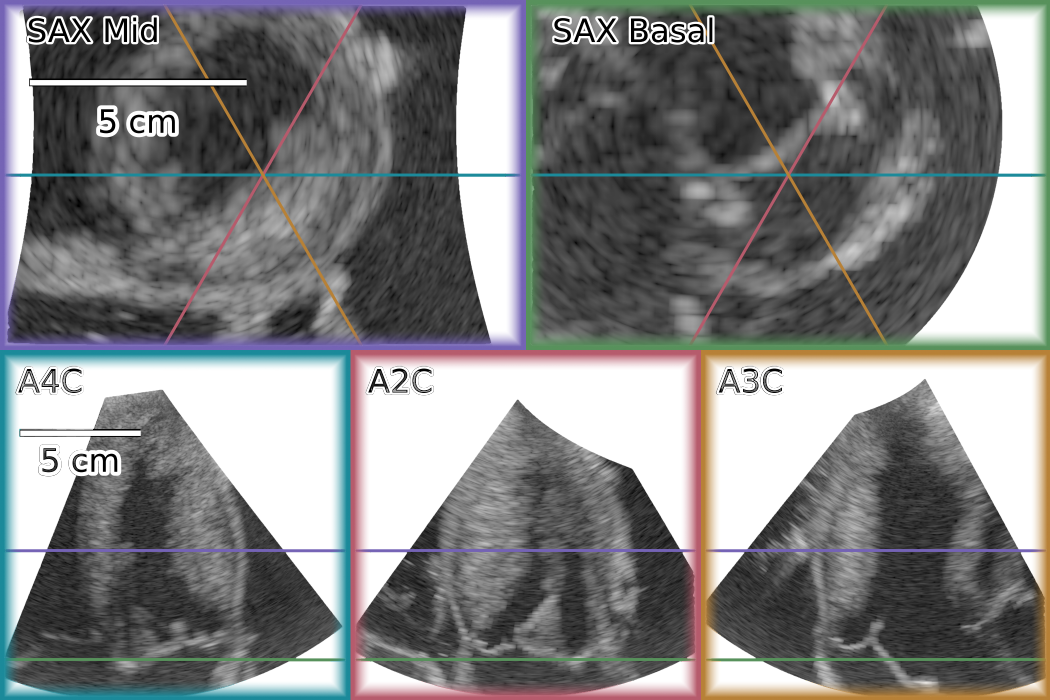}}%
\setbox0\hbox{\includegraphics{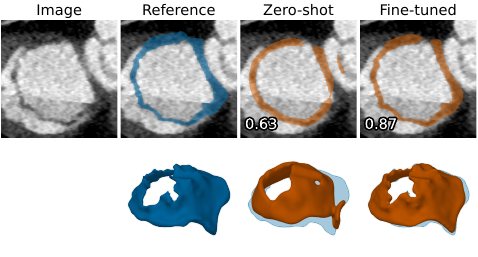}}%
\setbox0\hbox{\includegraphics{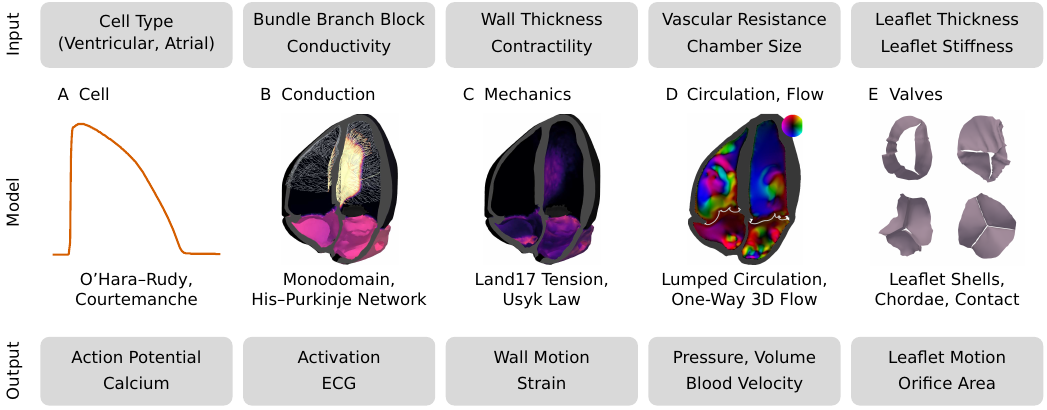}}%
\setbox0\hbox{\includegraphics{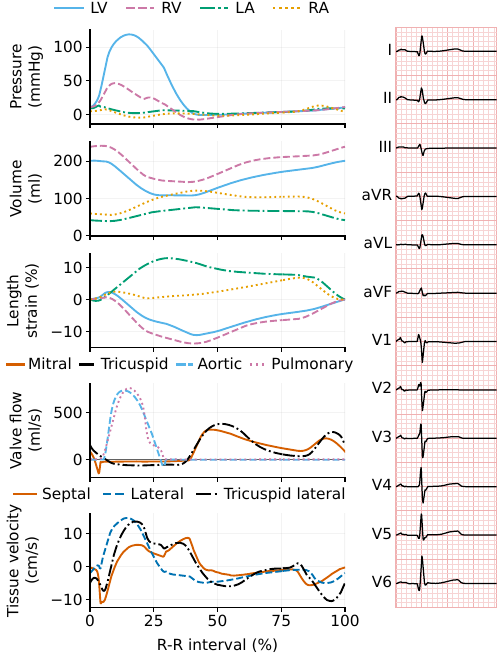}}%
\setbox0\hbox{\includegraphics{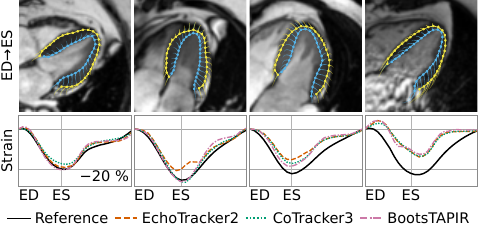}}%
\setbox0\hbox{\includegraphics{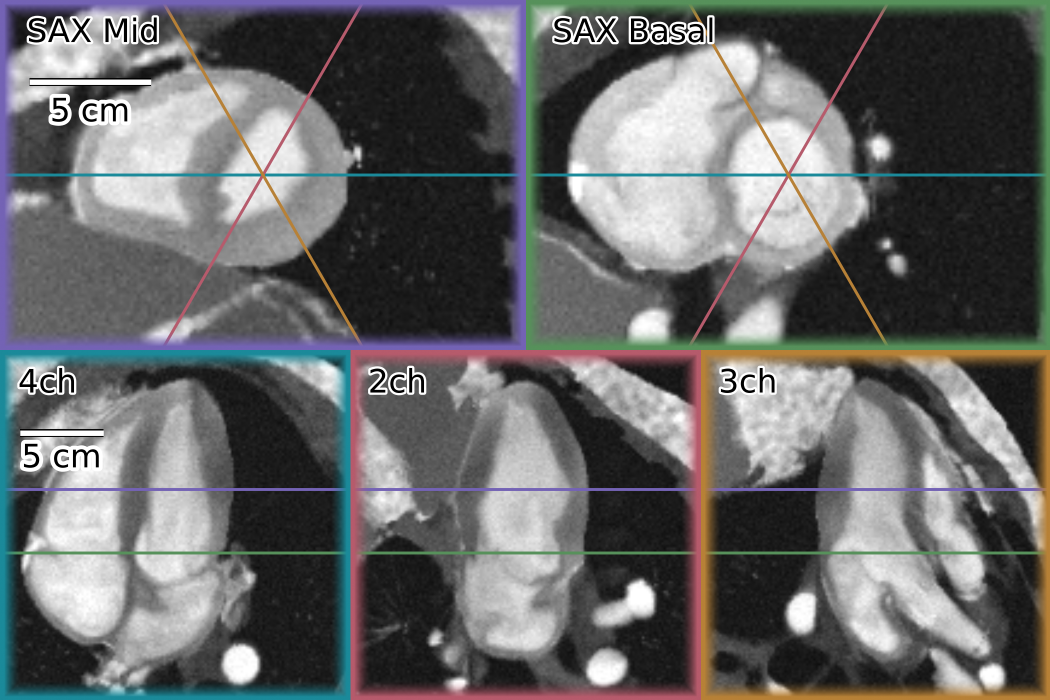}}%
\setbox0\hbox{\includegraphics{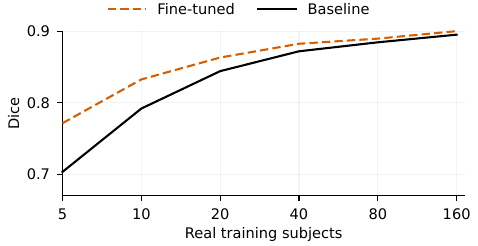}}%
\maketitle
\begin{figure*}[b]
\centering
\vspace{-8pt}%
\includegraphics[width=\textwidth]{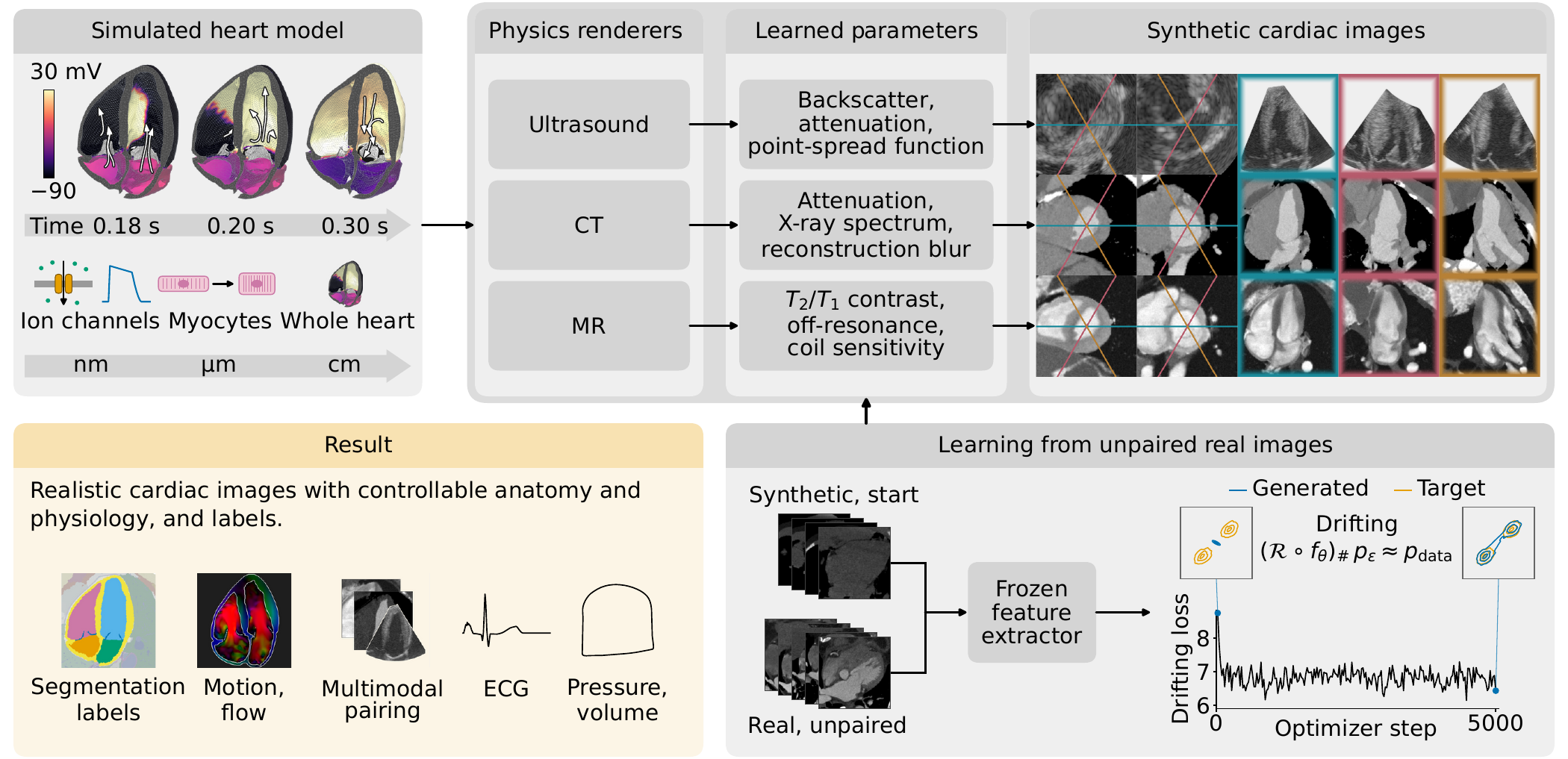}
\caption{One cardiac model is imaged by simulated ultrasound, CT, and MR scanners. Drifting fits tissue and acquisition parameters to unpaired real images. The simulation supplies labels such as segmentations, blood and tissue motion, ECG, pressure, and volume.}
\label{fig:visual-abstract}
\end{figure*}
\raggedbottom\afterpage{\flushbottom}
\begin{abstract}

We introduce CardioForger, a fast 4D cardiac simulation with physics-based image renderers whose parameter distributions are learned from real images.  The simulation couples cellular electrophysiology with whole-heart tissue mechanics, valve dynamics, circulation, and blood flow in a detailed four-chamber model with coronary vessels. Simulating one complete heartbeat takes about 20 minutes on an NVIDIA RTX 5090 GPU. Differentiable 4D renderers turn the same simulated heartbeat into ultrasound, computed tomography, and magnetic resonance images with inherent labels. Drifting learns distributions of tissue and acquisition parameters from unpaired, unlabeled real images. The simulated anatomy, motion, and labels stay unchanged. We show that drifting reduces feature distance to real images significantly, and that our generated synthetic data improves fine-tuning performance on downstream tasks.
\ifpreprint\textbf{Code is available at \href{https://github.com/Ahus-AIM/CardioForger}{github.com/Ahus-AIM/CardioForger}.}\else\textbf{Code and data will be made public upon publication.}\fi

\end{abstract}

\section{Introduction}
\label{sec:intro}
Cardiac image analysis concerns both the structure of the heart and its function over time. Beyond anatomical boundaries, this includes myocardial deformation and blood flow, which each imaging modality and acquisition protocol observes differently. Foundation models pretrained on large collections of unlabeled images~\cite{harsyNnFoundation3DFoundation2026,veenboerTAPCT3DTaskAgnostic2025,fuDevelopmentValidationVersatile2026} reduce the need for annotated data, but training and evaluating task-specific models still depend on reference labels. Acquiring these at scale is difficult, and dense reference measurements of motion and flow are rarely available, so references are typically manual annotations or the output of other algorithms~\cite{yang_echotracker2_2027}. Recordings of the same heart with several modalities are rarer still. Synthetic data can provide exact labels and matched modalities, provided that the generated images are realistic and consistent with the underlying anatomy and motion. Beyond augmenting existing datasets, such data could support learning of tasks that are otherwise difficult to study, including the inference of physiological quantities that cannot currently be measured in vivo at a large scale.

Recent generative models have made substantial progress toward realistic medical image and signal synthesis~\cite{cao2026anatomy,reynaud2024echonet,lai_diffusets_2025}. Their outputs can even be controlled through clinical measurements or observations from another modality~\cite{li2025echopulse,fang2026ecgflowcmr}, but what these models can generate is bounded by the \textit{already available training data}. 

Physics-based simulation can generate anatomy and dynamics from which multiple observations and their labels are derived. Prior work has established dynamic cardiac phantoms~\cite{segars4DXCATPhantom2010}, physiological heart simulations~\cite{segarsIncorporationLivingHeart2019, gerachElectroMechanicalWholeHeartDigital2021} and ultrasound (US)
and magnetic resonance (MR) image synthesis from the same virtual patients~\cite{zhouFrameworkGenerationRealistic2018}. 

However, physics simulations are costly, and detailed whole-heart simulations can require several hours on hundreds of CPU cores~\cite{roderoAdvancingClinicalTranslation2023}. Image realism is also limited, since tissue and acquisition parameters are often predefined and may fail to capture the full variability of real images.

To address these issues, we combine an efficient 4D cardiac simulation with physics-based image renderers whose parameter distributions are learned from real images. The simulation covers cellular electrophysiology, mechanics, circulation, valve dynamics, and intracardiac blood flow.

Generative drifting, in the feature space of frozen pretrained feature extractors, learns distributions of tissue and acquisition parameters, which requires neither known target acquisition parameters nor paired multimodal recordings. In short, our contributions are:

\begin{itemize}
    \item \textbf{Fast 4D cardiac simulation} on a single GPU, combining electromechanics, valve dynamics, and blood flow, with one cardiac cycle simulated in about 20 minutes.

    \item \textbf{Differentiable physics-based synthesis} of US, CT, and MR images.
    
    \item \textbf{Physics-constrained generative drifting}~\cite{dengGenerativeModelingDrifting2026} for learning distributions of tissue and acquisition parameters from unpaired, unlabeled images while preserving the simulated anatomy and dynamics.

\end{itemize}
We name our framework \textbf{CardioForger} and study its utility through drifting parameter recovery and by using our generated data on several downstream tasks (\Cref{fig:visual-abstract}).

\section{Related Work}
\label{sec:related}

\textbf{Latent diffusion~\cite{Rombach_2022_CVPR} and other generative models} learn anatomical, temporal, and appearance variations from data, and have been the dominant data-driven method for medical image generation in the last few years~\cite{schilling_3d_2026}. The typical approach involves using annotated data to provide control over generation, such as computed tomography (CT) with anatomical masks for volumetric CT synthesis in MAISI and MAISI-v2~\cite{guo_maisi_2025,zhao2026maisi}, or CT and MR from segmentation-derived intensity priors in seg2med~\cite{yangSeg2medBridgeArtificial2025}. For cardiac imaging, generative models have been applied to CT~\cite{seyfarthVolDiTControllableVolumetric2026} and X-ray coronary angiography~\cite{zhao_leveraging_2026}; to 4D cardiac anatomy and MR image synthesis~\cite{cao2026anatomy,qiaoCHeartConditionalSpatioTemporal2024,seyfarth2026cardiodit} and ECG-conditioned generation~\cite{fang2026ecgflowcmr,ding2026generating}; to US for video generation conditioned on ejection fraction, ECG, or a single frame~\cite{reynaud2024echonet,li2025echopulse,zhang2026echovdiff}; and to ECG itself~\cite{wang2026se,lai_diffusets_2025}. %
Similarly, methods have been developed to either generate different medical imaging modalities from the same model~\cite{zhanMedm2gUnifyingMedical2024} or translate between them~\cite{chooSliceconsistent3DVolumetric2024}, even for cardiac imaging in particular~\cite{choudhury_cross-modal_2026}.  
These advances address important aspects of the synthesis problem, but some require annotated data to control generation. Furthermore, realistic images of several modalities need not show the same heart, and they come without the motion and flow fields behind them.

\textbf{Physics-based simulation} derives images from an explicit model of the heart and the scanner, so labels follow from the simulated state. Gerach et al.~\cite{gerachElectroMechanicalWholeHeartDigital2021} coupled electrical activation, myocardial mechanics, and circulation in a whole-heart model, with the CardioMechanics framework providing an open-source implementation~\cite{gerachCardioMechanics2023}. Gerach and Loewe~\cite{gerachDifferentialEffectsMechanoelectric2024} subsequently investigated mechano-electric feedback within this setting. Resolving intracardiac blood flow adds spatial velocity and pressure fields to chamber-level circulation models. Bucelli et al.~\cite{bucelli_mathematical_2023} coupled three-dimensional flow to myocardial deformation through fluid--structure interaction in the left heart, and Zingaro et al.~\cite{zingaroElectromechanicsdrivenFluidDynamics2024} simulated it across all four chambers using electromechanically computed heart motion.

In contrast to these simulated hearts, the 4D XCAT phantom~\cite{segars4DXCATPhantom2010} takes its cardiac and respiratory motion from medical images and offers configurable anatomy. Zhou et al.~\cite{zhouFrameworkGenerationRealistic2018} combined electromechanically simulated motion with image templates and physical US and MR simulators to generate observations with known myocardial deformation.

Physics-based image simulators connect anatomical scenes to simulated acquisitions. For US, SIMUS, 3D-FQFlow, and MUSiK model propagation and received echoes, including Doppler signals from blood flow and tissue motion and acquisitions from multiple probe positions~\cite{garciaSIMUSOpensourceSimulator2022,cigierSIMUSOpensourceSimulator2022,garciaSIMUS3OpensourceSimulator2024,fuDevelopingOpenSourceFramework2026,chanMUSiKOpenSource2026}. For CT, DukeSim and XCIST combine X-ray interactions with scanner models~\cite{abadiDukeSimRealisticRapid2019,wuXCISTOpenAccess2022}. For MR, MRXCAT and CMRsim model MR signals and acquisition effects for moving anatomy and blood flow~\cite{wissmannMRXCATRealisticNumerical2014,weineCMRsimPythonPackage2024}. These tools provide labels by construction, but their tissue and acquisition parameters are not learned from real images.

\textbf{Synthetic-to-real adaptation} addresses the realism gap that may arise when simulated images differ in appearance from real ones. The simplest approach is domain randomization, which randomly samples scene and acquisition parameters from some selected distribution. SyntheX combines this strategy with realistic X-ray simulation to improve generalization to real images~\cite{gaoSyntheticDataAccelerates2023}. SinoSynth varies physically motivated cone-beam CT acquisition and artifact parameters to generate training data for image-quality enhancement~\cite{pangSinoSynthPhysicsBasedDomain2024}.

Going a step further, real images can guide changes to the synthetic appearance. Gilbert et al.~\cite{gilbertGeneratingSyntheticLabeled2021} applied unpaired image translation to images derived from cardiac anatomical models to generate US images for segmentation training. ConPres uses anatomical labels to constrain the adaptation of physics-based US simulations to the appearance of real images~\cite{tomarContentPreservingUnpairedTranslation2021}.

Finally, learning can act on the parameters inside the renderer. LOTUS optimizes tissue-specific parameters of a differentiable US renderer using a downstream segmentation objective~\cite{greenspan_lotus_2023}. What remains open is learning from real images how the renderer's tissue and acquisition parameters vary (a distribution, as opposed to a point estimate), while keeping image formation physics-based.

\textbf{We introduce CardioForger}, which builds on the electromechanical formulation of Gerach and Loewe~\cite{gerachDifferentialEffectsMechanoelectric2024} and on generative drifting~\cite{dengGenerativeModelingDrifting2026}, which trains a one-step generator so that its outputs match the distribution of a set of target samples and therefore needs no paired data.%

\section{Methods}
\label{sec:method}
We describe our image synthesis pipeline in three parts: (1) the cardiac model, (2) the differentiable physics-based renderers, and (3) generative drifting to learn their tissue and acquisition parameters.
\subsection{Cardiac Model}
\begin{figure}[t]
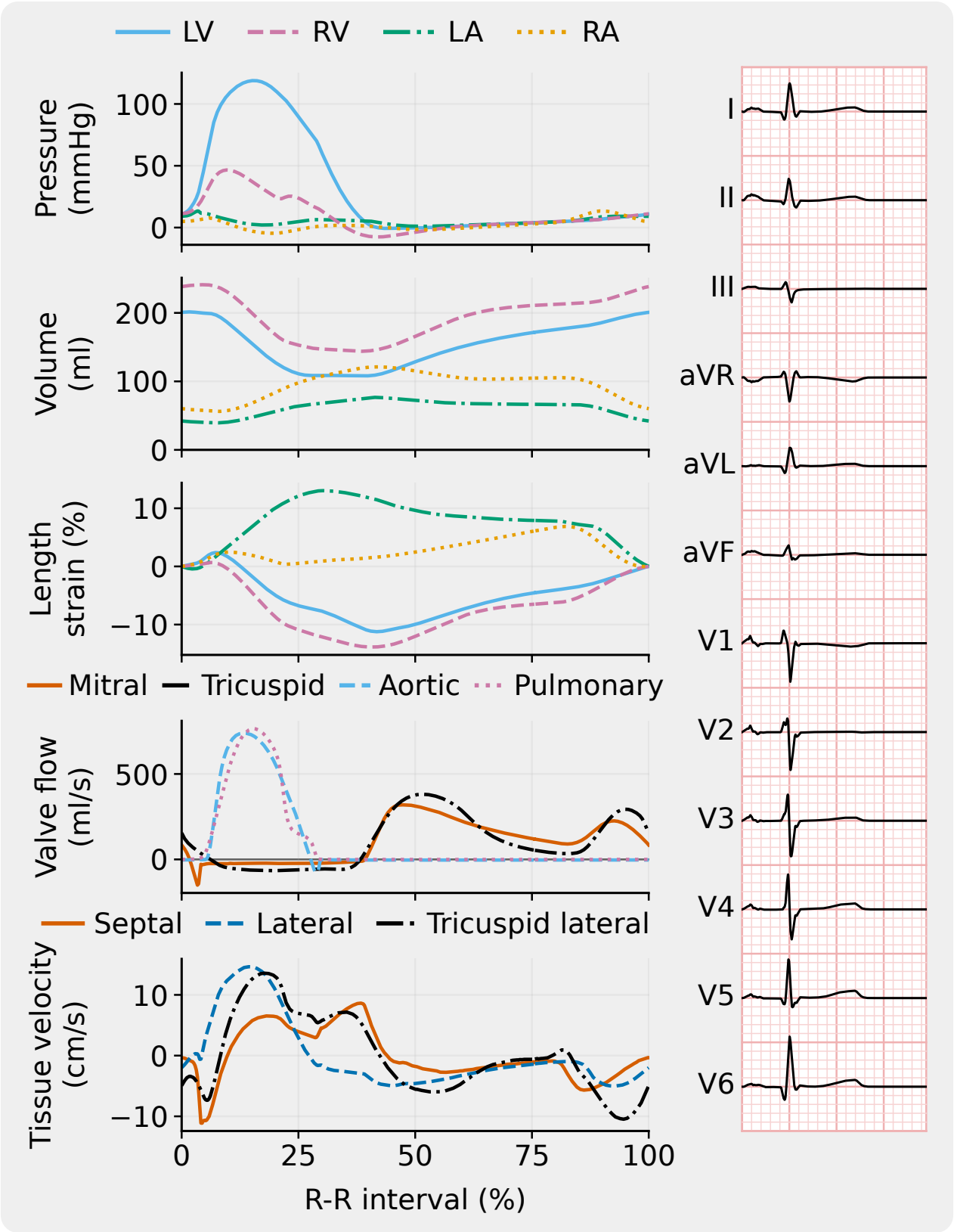

\centering
\figbox{\columnwidth}{figures/model-signals.pdf}
\caption{Signals from one simulated beat. This example shows signs of increased RV pressure, impaired ventricular and atrial strain, and chamber enlargement.}
\label{fig:model-summary}
\end{figure}

Our cardiac model combines electrophysiology, tissue mechanics with active contraction, a lumped-parameter circulation model with four heart valves, and intracardiac blood flow. It builds on the CardioMechanics whole-heart electromechanical framework~\cite{gerachElectroMechanicalWholeHeartDigital2021,gerachCardioMechanics2023,gerachDifferentialEffectsMechanoelectric2024}; our additions are single-precision solvers for consumer GPUs, explicitly moving valve leaflets and their dynamics, and blood flow. 
The components operate at different spatial and temporal scales. Electrophysiology is the finest and fastest, with cellular and tissue electrical activity advanced on a myocardial mesh of 1.4 million nodes and a conduction network. Tissue mechanics follow on a coarser solid mesh, coupled to the lumped circulation. The saved cardiac history (myocardial movement) then drives the detailed valve and blood-flow simulations. We save the coordinates, velocities, electrical potential, and mechanical strain of the cardiac tissue, and the velocity and pressure fields of the blood flow, every \SI{2}{ms}.
\Cref{fig:model-summary} shows some components and their observations. The supplement gives the time steps, mesh sizes, and numerical methods used to solve the coupled nonlinear systems.

We use the MR-derived four-chamber reference anatomy~\cite{tobiasgerachFourChamberHumanHeart2024}, which includes the roots of the great vessels and which we manually modified to add all four valves. The model distinguishes atrial and ventricular myocardium, vessel walls, fibrous structures, and valve leaflets and annuli. Local fiber, sheet, and sheet-normal directions make the myocardium mechanically anisotropic~\cite{gerachElectroMechanicalWholeHeartDigital2021}. To provide realistic anatomical surroundings for image synthesis, the simulated heart can be placed within CT-derived thoraces after the cardiac simulation. We use a chest from the CADS dataset~\cite{xuCADSComprehensiveAnatomical2026}, whose organ labels come from TotalSegmentator~\cite{wasserthalTotalSegmentatorRobustSegmentation2023}.

Electrical activation is initiated by an applied stimulus in the sinoatrial region and propagates through the myocardium according to the monodomain model~\cite{potseComparisonMonodomainBidomain2006}. Ionic currents and calcium dynamics follow the Courtemanche atrial~\cite{courtemancheIonicMechanismsUnderlying1998} and O'Hara--Rudy ventricular~\cite{oharaSimulationUndiseasedHuman2011} cell models. A functional atrioventricular (AV) node connects atrial activation to the ventricular conduction system, introducing recovery-dependent conduction delays and refractoriness based on Karlsson et al.~\cite{karlssonNoninvasiveCharacterizationHuman2021}. Ventricular activation then spreads through a model of the fast conduction system (the His--Purkinje network)~\cite{camps_digital_2024}, coupled in both directions to the myocardium. Myocardial deformation also updates the geometry used for electrical propagation~\cite{gerachDifferentialEffectsMechanoelectric2024}.

Intracellular calcium and fiber stretch drive a model of human cardiomyocyte contraction~\cite{landModelCardiacContraction2017}, which yields the active tension that deforms the tissue. The deformation follows the momentum balance of the heart wall~\cite{gerachElectroMechanicalWholeHeartDigital2021}, in which active tension and the elastic response of the tissue balance the blood pressure in the chambers and contact with surrounding structures. The passive myocardium is anisotropic~\cite{usykEffectLaminarOrthotropic2000}, with its stiffness set by the fiber architecture, and the other tissues are neo-Hookean.

A lumped-parameter circulation model, adapted from Gerach et al.~\cite{gerachElectroMechanicalWholeHeartDigital2021}, connects the four chambers to the systemic and pulmonary circulation through vessel resistance, vessel elasticity, and valves. 
It sets the chamber pressures acting on the inner walls, given the chamber volumes from the mechanics.
The valve rings move with the heart wall, and the leaflets open and close passively with the pressure difference across them.

Blood flow in the chambers and aortic root follows from the incompressible Navier--Stokes equations in the blood volume, bounded by the moving walls and valve surfaces.

We validated our model via manual inspection of morphology, strain curves, ECG, and pressure--volume curves; comparison with normal ranges; and a radiologist's review of the generated images for visible errors.

\subsection{Generating Imaging Data}
All modalities observe the same moving anatomy, and each is simulated by explicitly modeling the physical components of the acquisition. Tissue-specific properties (acoustic for US, X-ray attenuation for CT, and proton density and relaxation times for MR), the scanner (its geometry, signal generation, and sampling), and the relative patient--scanner pose determine the measured signal, from which the image is formed as on a real scanner.
\Cref{tab:inputs} summarizes the tissue and acquisition parameters that can be changed. The renderers are differentiable and implemented in PyTorch and CUDA, and described in detail in the supplement.

\begin{table}[t]
\centering
\caption{A subset of inputs that can be changed, in addition to the patient--scanner pose. The renderers are differentiable with respect to these values. The supplement gives the full list.}
\label{tab:inputs}\ifpreprint\label{M-tab:inputs}\fi
\footnotesize
\renewcommand{\arraystretch}{1.15}
\setlength{\tabcolsep}{3pt}
\begin{tabularx}{\columnwidth}{@{}l>{\raggedright\arraybackslash}X>{\raggedright\arraybackslash}X@{}}
\toprule
 & \textbf{Tissue parameters} & \textbf{Scanner parameters} \\
\midrule
US & Scattering, speckle, fiber & Pulse, blur, noise, gain, display \\
CT & Attenuation, iodine, texture & Dose, noise, beam, scatter, blur \\
MR & Proton density, $T_1$, $T_2$, texture & Field, flip angle, coils, noise \\
\bottomrule
\end{tabularx}
\end{table}

\subsection{Learning Image-Formation Distributions}
For a given real dataset, the exact tissue and acquisition parameters behind its appearance are unknown, and they vary between patients, scanners, and protocols. We therefore learn a distribution over these parameters using generative drifting~\cite{dengGenerativeModelingDrifting2026}, so that images rendered from simulated cardiac states match the distribution of unpaired, unlabeled real images. Only these parameters are adapted; the simulated anatomy and motion, and hence the labels, are unchanged.

We generate an image $\mathbf{x}$ with a differentiable physics-based renderer $\mathcal{R}$ from a precomputed cardiac state $\mathbf{a}$ (anatomy, motion and blood flow), and $d$ tissue and acquisition parameters. The parameters are generated from \mbox{$f_\theta:\mathbb{R}^{16}\to\mathbb{R}^{d}$}, a multilayer perceptron (MLP) applied to Gaussian noise $\boldsymbol{\epsilon}\sim p_{\epsilon}=\mathcal{N}(\mathbf{0},\mathbf{I})$, so that $\mathbf{x}=\mathcal{R}\bigl(f_\theta(\boldsymbol{\epsilon}),\mathbf{a}\bigr)$. Following Deng et al.~\cite{dengGenerativeModelingDrifting2026}, we train $f_\theta$ so that the distribution $q_\theta$ of generated images, for cardiac states $\mathbf{a}$ from the simulation, matches the distribution $p_{\mathrm{data}}$ of the real target images,
\begin{equation}
q_\theta=(\mathcal{R}\circ f_\theta)_{\#}\,p_{\epsilon}\;\approx\;p_{\mathrm{data}},
\label{eq:drifting}
\end{equation}
where $q_\theta$ is the distribution of images obtained by sampling $\boldsymbol{\epsilon}\sim p_{\epsilon}$ and rendering (the pushforward, $\#$). Drifting does this by comparing features $\phi(\mathbf{x})$ of generated images with those of the target images.

Notably, because our renderers $\mathcal{R}$ are physics-based, $\phi$ can be a feature extractor operating on slices or volumes (2D or 3D), which speeds up drifting compared to using 4D features. In this work, $\phi$ is frozen TAP-CT (3D)~\cite{veenboerTAPCT3DTaskAgnostic2025} for CT, CineMA (2D)~\cite{fuDevelopmentValidationVersatile2026} for MR, and custom masked autoencoders (2D and 3D) trained with L1 reconstruction loss for US. Gradients through the renderer $\mathcal{R}$ update $f_\theta$, allowing the generated image distribution to change through the tissue and acquisition parameters.

\section{Experiments}
\label{sec:experiments}
We first test whether generative drifting recovers tissue and acquisition parameters, for single known targets and for distributions of parameters. We then drift the generators toward unpaired real images and test whether pretraining on the resulting synthetic data improves downstream tasks on real data. All images are rendered from precomputed cardiac beats that span different morphologies, conduction disturbances, and arrhythmias. We simulate transthoracic US, contrast-enhanced cardiac CT, and balanced steady-state free precession (bSSFP) cine MR. The synthetic training sets contain 4,152 2D US frames for segmentation, 2,351 3D US volumes, 447 and 453 2D+t US videos for tissue Doppler estimation and speckle tracking, 310 3D CT volumes, and 402 2D+t MR cines; each has a validation set.

\subsection{Parameter Recovery}
These toy experiments use generated targets, so the true parameters are known. We train $f_\theta$ by drifting in the feature space of a frozen feature extractor. The target and initial render share anatomy, while the initial parameters are deliberately displaced from the target.

\begin{figure}[t]
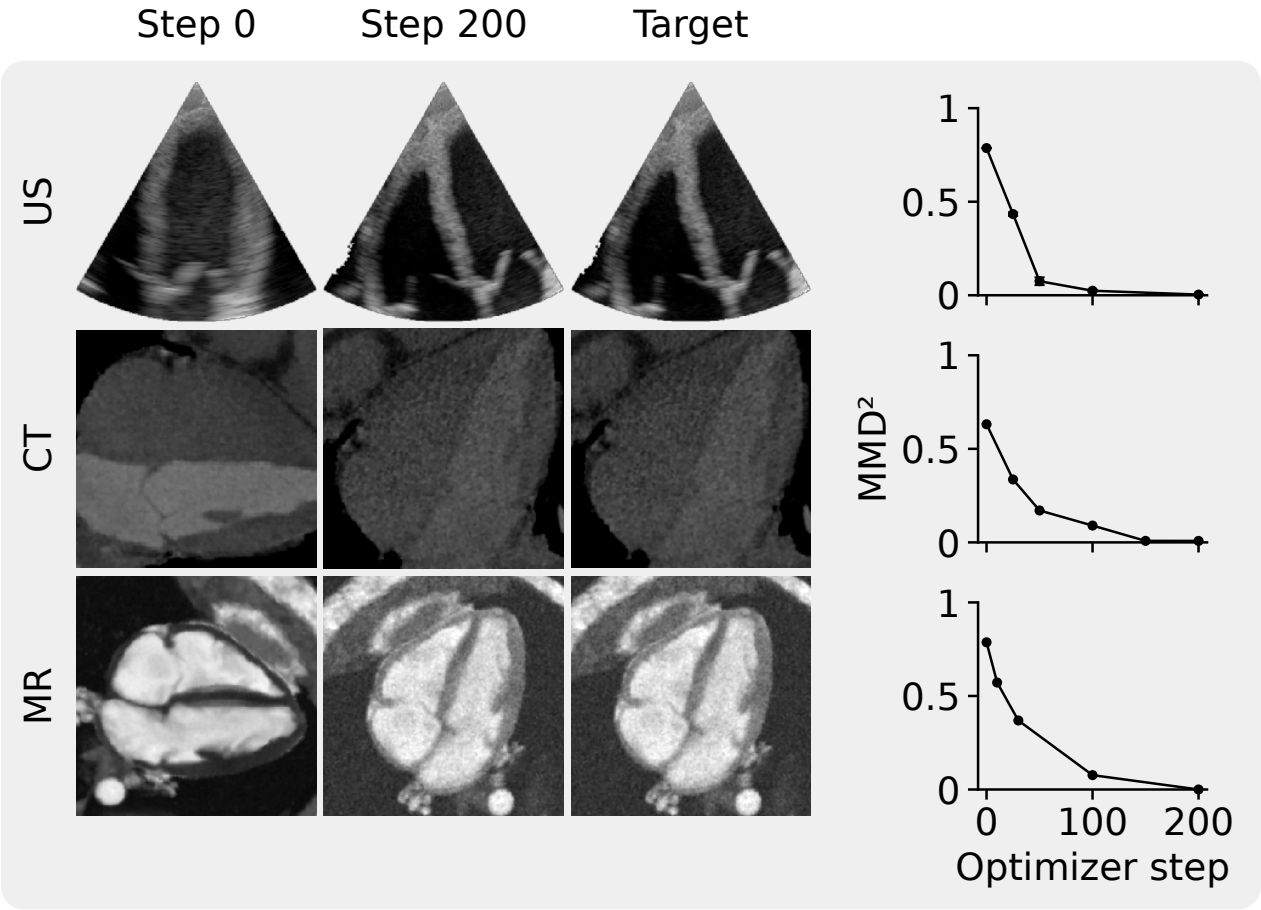

\centering
\figcards{\columnwidth}{figures/drifting-point-overview.pdf}{241.2}{168.48}{0/150.5/160/159.6/0/-1.5,0/0/160/150.5/0/10.85,160/0/241.2/168.48/160/10.85}{-4.19/10.28/245.39/178.42}
\caption{Generated-target recovery, drifting towards a target with known parameters. The fourth column shows the squared maximum mean discrepancy between each step and target.}
\label{fig:parameter-recovery}
\end{figure}

\Cref{fig:parameter-recovery} shows the results after 200 steps. Qualitatively, the recovered image looks identical to the generated target, and the squared Maximum Mean Discrepancy (MMD) between generated and target images is reduced by more than 98\% in all cases. The parameters, including the rigid pose between scanner and patient, were recovered closely across modalities. Details are reported in the supplement.

\subsection{Recovering Parameter Distributions}
\begin{figure}[t]
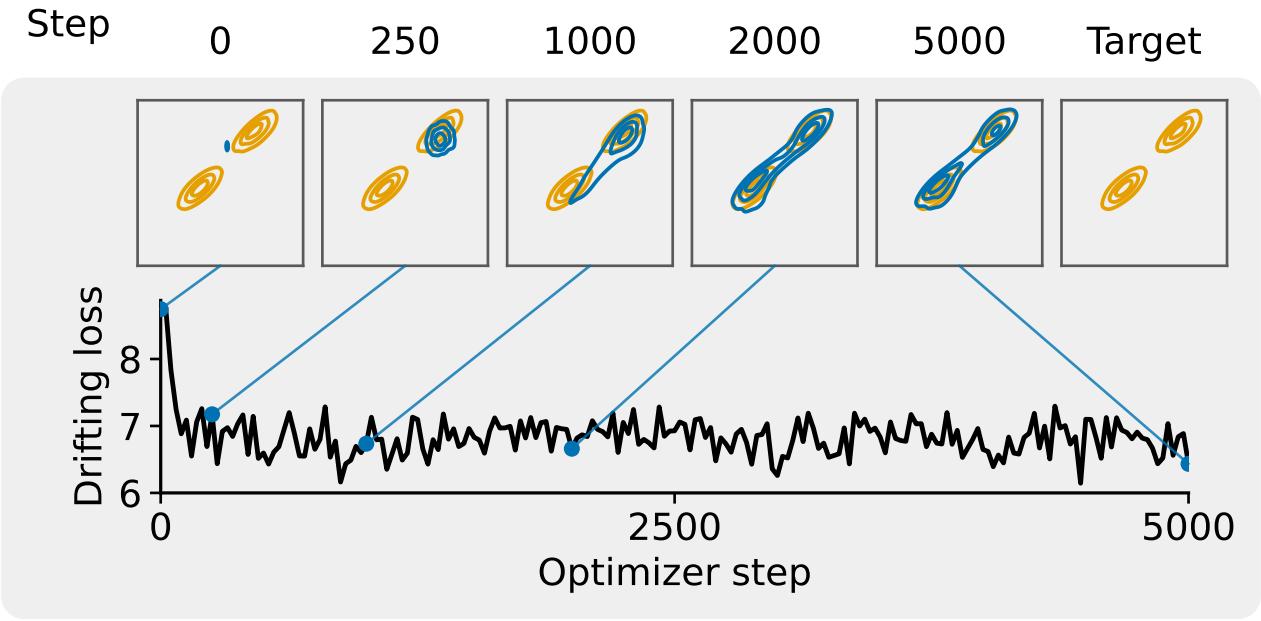

\centering
\figcards{\columnwidth}{figures/drifting-distribution-us-bimodal-progress-singlecolumn.pdf}{227.7}{104.35}{0/0.75/227.7/10.88/0/0,0/10.88/227.7/104.35/0/16.81}{-3.95/12.98/231.65/114.24}
\caption{Progress of the two-mode US experiment. Density contours of angular blur and receiver noise for generated and target parameters at increasing numbers of steps.}
\label{fig:distribution-recovery-us-bimodal-progress}
\end{figure}

Next, we test whether drifting recovers distributions of tissue and acquisition parameters. For each modality, we train $f_\theta$ on targets rendered with independently sampled truncated Gaussian parameters and evaluate on held-out targets. Across US, CT, and MR, relative errors are at most 6\% (means) and 13\% (standard deviations). As real data may combine scanners and protocols, we test a bimodal distribution of angular blur and receiver noise in US. As shown in \Cref{fig:distribution-recovery-us-bimodal-progress}, parameters progressively capture both modes.

\begin{table*}[t]
\centering
\caption{Results on evaluation tasks. Zero-shot refers to the freshly initialized model trained exclusively on synthetic data, fine-tuned refers to this model fine-tuned on real data, while baseline refers to training on real data only. Segmentation is evaluated using the Dice similarity coefficient, tissue Doppler estimation using mean absolute error (MAE), and speckle tracking using mean distance error (MDE).
}

\label{tab:downstream-tasks}\ifpreprint\label{M-tab:downstream-tasks}\fi
\footnotesize
\renewcommand{\arraystretch}{1.15}
\setlength{\tabcolsep}{2pt}
\begin{tabular*}{\textwidth}{@{\extracolsep{\fill}}lllllccc@{}}
\toprule
\textbf{Modality} & \textbf{Dim.} & \textbf{Downstream task} & \textbf{Real dataset} & \textbf{Metric} & \textbf{Zero-shot} & \textbf{Fine-tuned} & \textbf{Baseline} \\
\midrule
US & 2D & LV cavity, LV myocardium and LA cavity segmentation & CAMUS~\cite{leclercDeepLearningSegmentation2019} & Dice $\uparrow$ & 0.689 & \textbf{0.914} & 0.908 \\
US & 3D & LV cavity segmentation & EchoXFlow~\cite{stenhedeEchoXFlowBeamspaceEchocardiography2026} & Dice $\uparrow$ & 0.747 & 0.907 & 0.907 \\
US & 2D+t & Tissue Doppler Imaging from B-Mode & EchoXFlow~\cite{stenhedeEchoXFlowBeamspaceEchocardiography2026} & MAE (\si{cm/s}) $\downarrow$ & 1.880 & \textbf{1.168} & 1.195 \\
US & 2D+t & Myocardium speckle tracking & EchoXFlow~\cite{stenhedeEchoXFlowBeamspaceEchocardiography2026} & MDE (\si{mm}) $\downarrow$ & 2.418 & \textbf{1.744} & 1.842 \\
CT & 3D & Mitral valve segmentation & MVAA~\cite{hammadMitralValveAnatomy2026} & Dice $\uparrow$ & 0.603 & \textbf{0.830} & 0.828 \\
MR & 2D & LV and RV chamber and myocardium segmentation & M\&Ms-2~\cite{martin-islaDeepLearningSegmentation2023} & Dice $\uparrow$ & 0.502 & \textbf{0.900} & 0.895 \\
\bottomrule
\end{tabular*}
\end{table*}

\subsection{Drifting on Real Images}
We now use drifting to make our generator resemble real images more closely. Although the renderers can generate 4D data, we fit the tissue and acquisition parameters in 2D or 3D, depending on the computational cost and the available pretrained feature extractors.

\begin{figure}[t]
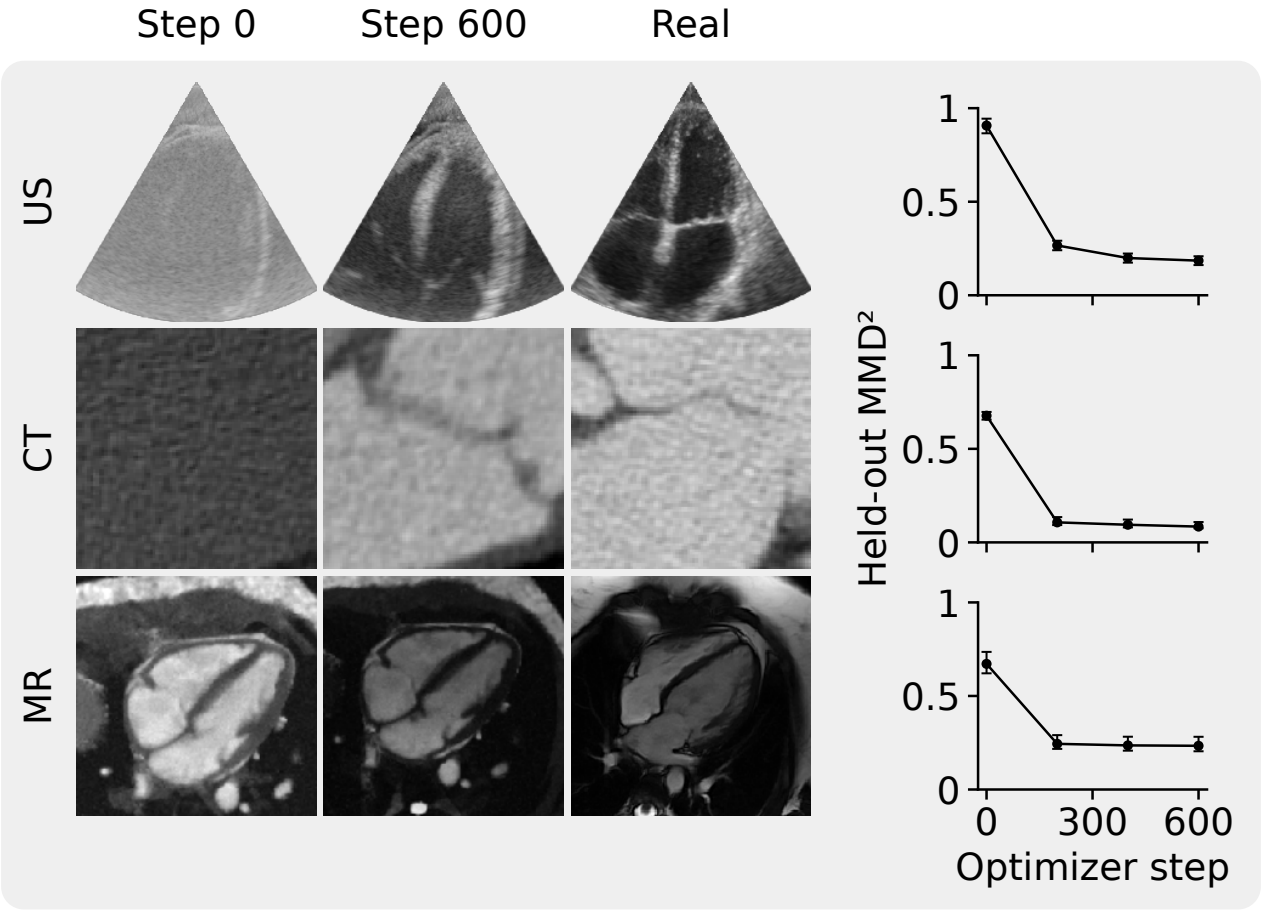

\centering
\figcards{\columnwidth}{figures/drifting-real-overview.pdf}{241.2}{168.48}{0/150.5/160/159.6/0/-1.5,0/0/160/150.5/0/10.85,160/0/241.2/168.48/160/10.85}{-4.19/10.28/245.39/178.42}
\caption{Drifting toward real US, CT, and MR data. Columns show the initial image, after drifting, and an unpaired real image. }
\label{fig:real-drifting}
\end{figure}

\Cref{fig:real-drifting} shows renderer-parameter drifting toward unpaired real EchoXFlow (US), MVAA (CT), and M\&Ms-2 (MR) images. The held-out MMD$^2$ to real images is reduced by 80\% for US, 65\% for MR, and 88\% for CT after 600 steps. Qualitatively, drifting learned the higher contrast of the left heart blood pool for CT and adjusted, for example, scale and gain for MR and US. 

\subsection{Evaluation on Downstream Tasks}
One motivation for synthetic cardiac image generation is to enable supervised learning for clinically relevant tasks where high-quality annotated real data are scarce. To assess the value of our synthetic data for real-world applications, however, we evaluate models on downstream tasks for which real annotated datasets are publicly available.

We evaluate in two settings. In the zero-shot setting, a model trained only on synthetic data is applied directly to real images. In the fine-tuning setting, a model pretrained on synthetic data is fine-tuned on real data and compared with the same model trained on real data only, at a matched total compute budget. For segmentation, we use nnU-Net~\cite{isenseeNnUNetSelfconfiguringMethod2021} with the default settings. US and MR segmentation are evaluated once on a reserved real test split. CT uses two-fold real-data validation after 100 synthetic pretraining epochs and 50 fine-tuning epochs, compared with 150 epochs from scratch, with 250 updates per epoch. For tracking in US and MR, we use EchoTracker2~\cite{yang_echotracker2_2027}. For tissue Doppler estimation, we use U-Mamba~\cite{maUMambaEnhancingLongrange2024}, the best-performing network in the EchoXFlow benchmark~\cite{stenhedeEchoXFlowBeamspaceEchocardiography2026}, with the same five-fold cross-validation (so the baseline number is the state-of-the-art).

For US, we evaluate tasks based on commonly used measures of cardiac function, namely chamber volumes, myocardial strain, and tissue velocities~\cite{langRecommendationsCardiacChamber2015, kober2026ESCGuidelines2026, thomasClinicalApplicationsStrain2025, mihos_speckle-tracking_2025}. These are chamber segmentation in 2D and 3D, speckle tracking, and tissue Doppler estimation from B-Mode images, on CAMUS~\cite{leclercDeepLearningSegmentation2019} and EchoXFlow~\cite{stenhedeEchoXFlowBeamspaceEchocardiography2026}. The tracking reference is the speckle-tracking annotations provided with EchoXFlow. For CT, we evaluate segmentation of the mitral valve, which supports the planning of structural heart interventions~\cite{praz2025ESCEACTS2025}, on the MVAA dataset~\cite{hammadMitralValveAnatomy2026}. Cardiac MR enables detailed assessment of ventricular volumes and myocardial mass~\cite{schulz-mengerStandardizedImageInterpretation2020}. We evaluate segmentation of the left ventricular (LV) and right ventricular (RV) cavities and the LV myocardium in four-chamber cine MR images using M\&Ms-2~\cite{martin-islaDeepLearningSegmentation2023}. 

\begin{figure}[t]
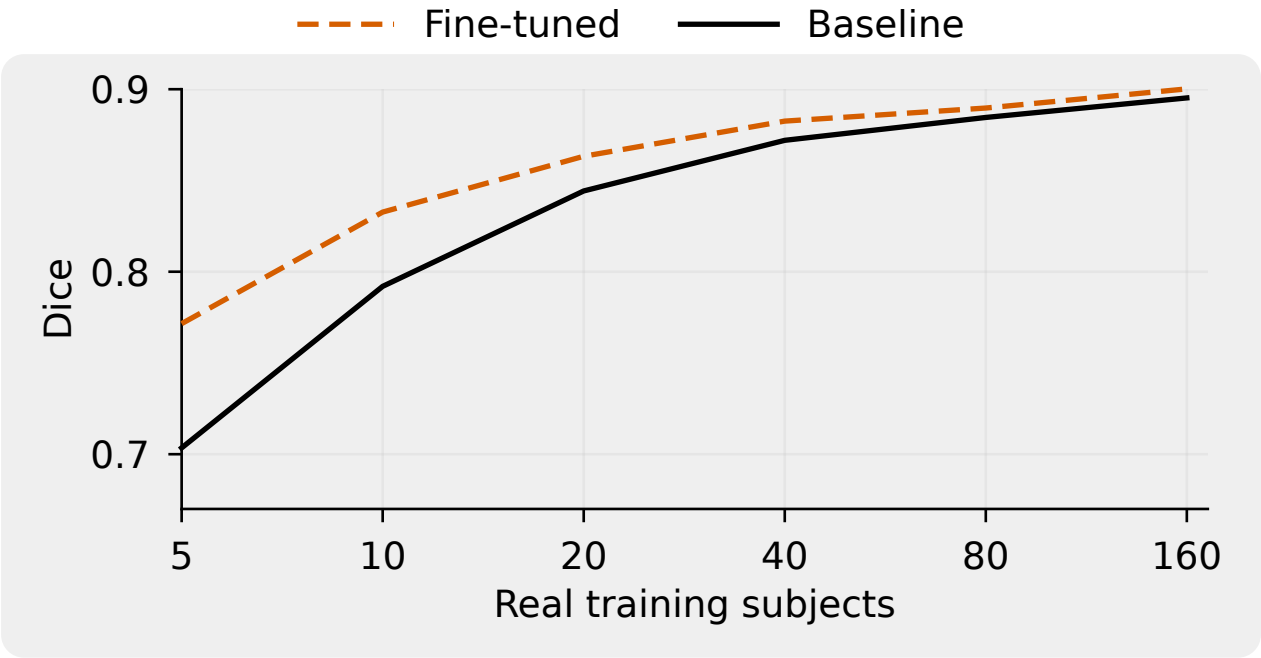

\centering
\figcards{\columnwidth}{figures/mr-training-size.pdf}{229.14}{118}{0/1.5/229.14/9.69/0/0,0/9.69/229.14/118/0/9.79}{-3.98/8.5/233.12/122.08}
\caption{MR segmentation Dice on the real test set against the number of real training subjects.}
\label{fig:mr-training-size}
\end{figure}

\begin{figure*}[t]
\centering
\includegraphics[width=\textwidth]{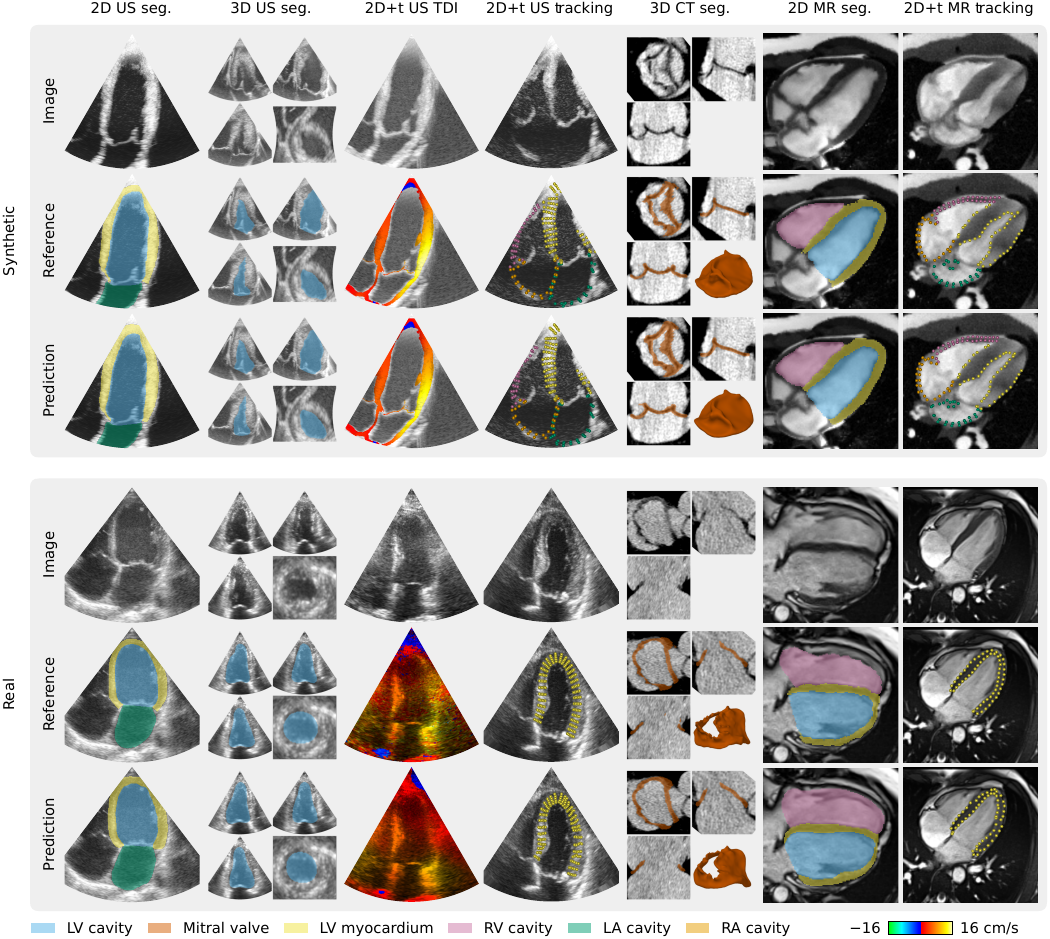}
\caption{Downstream predictions on synthetic and real data. Columns show 2D and 3D ultrasound (US) segmentation, tissue Doppler imaging (TDI) estimation, myocardial speckle tracking, CT mitral valve segmentation, and MR chamber segmentation and point tracking. TDI colors indicate tissue velocity (\si{cm/s}). For real tracking points, annotations are limited to the LV.}
\label{fig:downstream-predictions}
\end{figure*}

\Cref{fig:mr-training-size} shows that the gain from synthetic pretraining in MR segmentation grows as the number of real training subjects decreases.
\Cref{tab:downstream-tasks} summarizes the comparisons, and \Cref{fig:downstream-predictions} shows the references and predictions on real and synthetic data. Pretraining on synthetic data improves downstream performance on all tasks except 3D US segmentation, where the performance is equal. %

\begin{table}[!t]
\centering
\caption{MR myocardial tracking on 30 real four-chamber cines from M\&Ms-2, for the point trackers with their released weights and after fine-tuning on synthetic MR. Mean point error against manually corrected reference, and absolute error of strain.}
\label{tab:mr-tracking}
\footnotesize
\renewcommand{\arraystretch}{1.15}
\setlength{\tabcolsep}{2pt}
\begin{tabular*}{\columnwidth}{@{\extracolsep{\fill}}lcccc@{}}
\toprule
 & \multicolumn{2}{c}{\textbf{Mean} (\si{mm}) $\downarrow$} & \multicolumn{2}{c}{\textbf{Strain} (\%) $\downarrow$} \\
\textbf{Model} & Released & +\,Synthetic & Released & +\,Synthetic \\
\midrule
BootsTAPIR~\cite{cho_bootstap_2025} & 2.78 & \textbf{2.27} & 7.6 & \textbf{2.6} \\
CoTracker3~\cite{karaev_cotracker3_2025} & 2.56 & \textbf{2.29} & 6.1 & \textbf{4.5} \\
EchoTracker2~\cite{yang_echotracker2_2027} & 3.01 & \textbf{2.42} & 10.2 & \textbf{5.6} \\
\bottomrule
\end{tabular*}
\par\vspace{\floatsep}
\figcards{\columnwidth}{figures/mr-annotations.pdf}{229.14}{108.44}{0/0/229.14/99.13/0/0,0/99.13/229.14/108.44/0/100.61}{-3.98/-3.98/233.12/100.36}
\captionof{figure}{Reference annotations on four real MR cines at end-systole (ES), and the path of each point from end-diastole (ED). The curves show strain, the mean length change of the two contours for the reference (solid) and the fine-tuned trackers (dashed). The rightmost cine contains MR artifacts covering the LA.}
\label{fig:mr-annotations}
\end{table}

M\&Ms-2 has no annotations for myocardial motion. We therefore evaluate myocardial tracking against point tracks annotated in four-chamber cines under the supervision of a radiology resident specializing in cardiac MR deformation analysis. \Cref{fig:mr-annotations} shows four annotated cines. We release the annotations together with this publication. \Cref{tab:mr-tracking} shows MR tracking with three point trackers, BootsTAPIR~\cite{cho_bootstap_2025}, CoTracker3~\cite{karaev_cotracker3_2025}, and EchoTracker2~\cite{yang_echotracker2_2027} with their released weights and after ten epochs of fine-tuning on our synthetic MR cines. Fine-tuning lowered the mean point error on 30 real cines for all three models, with no real MR in training.

\subsection{Runtime and Memory}
All components run on a single NVIDIA RTX 5090 with \SI{32}{GB} of memory, mainly in single precision. Simulating one heartbeat (\SI{800}{ms}) takes approximately 20 minutes, and rendering takes at most ten minutes per volume or cine clip. We estimate that our model runs roughly 30 times faster than the original CPU-based implementation~\cite{gerachCardioMechanics2023} on eight cores of the same workstation. Full hardware and software specifications are given in the supplementary material.

\section{Discussion and Limitations}
\label{sec:discussion}

In this work, we introduce a physics-based cardiac model combined with differentiable image generation that can provide realistic multimodal training data with inherent labels. By adapting tissue and acquisition parameters using unpaired, unlabeled real images, we improve image realism while preserving the underlying simulated anatomy and motion. Our downstream experiments show that synthetic data can support zero-shot inference and improve performance after fine-tuning, although the benefits vary across tasks.

\begin{figure}[t]
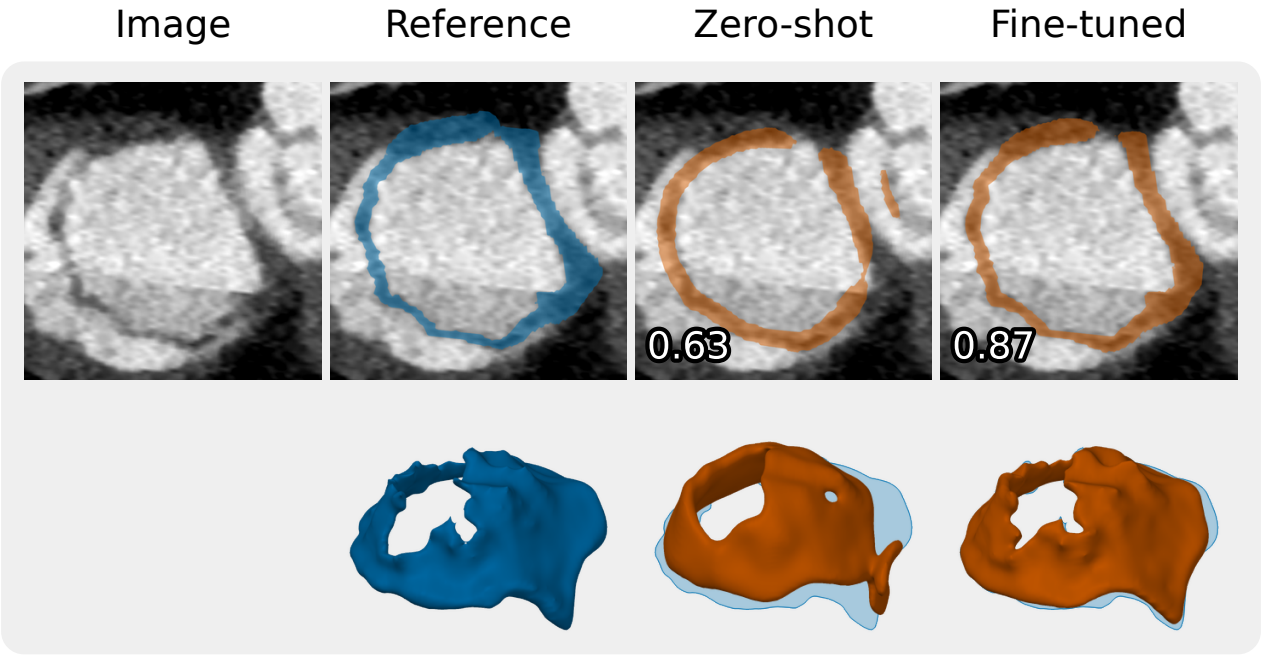

\centering
\figcards{\columnwidth}{figures/mitral-valve-predictions.pdf}{229.14}{123.27}{0/2/229.14/9.44/0/0,0/9.44/229.14/113.92/0/13.3}{-3.98/9.88/233.12/121.46}
\caption{MV segmentation in real CT, for the case with the median zero-shot Dice. Zero-shot is trained on synthetic data, while fine-tuned is also trained on real data. The shown case is held out.}
\label{fig:mitral-valve}
\end{figure}

Beyond improving performance on established tasks, CardioForger opens up new possibilities for supervised training of cardiac models by providing labels that are either scarce (e.g., multi-chamber strain), infeasible to obtain manually (e.g., 3D point tracking), or inherently noisy (e.g., tissue Doppler). \Cref{fig:downstream-predictions} shows, in particular, 2D point trajectories for all four chambers and derived tissue velocity that is restricted to myocardial tissue and free from typical Doppler artifacts. In the downstream tasks, training on synthetic data gave good zero-shot performance or improved performance after fine-tuning across all tasks, except for 3D US segmentation, where the test results were identical to training from scratch. \Cref{fig:mitral-valve} shows zero-shot and fine-tuned predictions for the median case in mitral valve segmentation. Although the zero-shot has a Dice score of 0.63 compared to fine-tuned Dice of 0.87, the difference is partly due to dataset-specific annotation conventions (thickness, what parts are included in the annotations, etc.). 

Cardiac models and image synthesis models can be placed on a scale from physics-based to data-driven. 
Physics-based models can simulate conditions such as bundle branch block without requiring training examples of those conditions, provided the underlying mechanisms are represented.
Fully physics-based models are, however, limited by the anatomical detail and physiological mechanisms they explicitly model, and detailed cardiac simulations have traditionally required hours to days of computation on CPU clusters~\cite{gerachElectroMechanicalWholeHeartDigital2021,zingaroElectromechanicsdrivenFluidDynamics2024}.
Our work is a hybrid model combining a large physics-based part and a small neural network that learns a distribution of plausible tissue and acquisition parameters. 
Restricting adaptation to these parameters may limit how closely synthetic images can match real image distributions compared with less constrained generative models. 
However, this constraint preserves the simulated anatomy and motion instead of allowing them to be freely altered by a learned generator. 

Because the goal of the cardiac model was to efficiently generate data for medical imaging, the spatial and temporal resolution was optimized for speed, since finer detail would be lost at the spatial scale of the images. Existing cardiac models may provide more detailed fluid dynamics, electrical propagation, or mechanical behavior, but in turn cannot run in single precision on a GPU. The detailed fluid dynamics are simulated after the mechanics, and they are not yet coupled to broader physiological regulation, nor is oxygen transport via the coronary arteries modeled. Future work could build upon the present model to include more physiological coupling.

We show in toy experiments that parameters are recovered with high precision using drifting, but it should not be assumed that drifting recovers tissue and acquisition parameters uniquely from real data. First, the system might be underdetermined, making unique recovery impossible. Second, drifting will only minimize distance in the feature space of the selected feature extractor. 
Future work could explore adapting our framework to be more data-driven by adding more learnable blocks inside or after the physics-based generators (e.g., adding residual CNN or attention blocks on the generated output, or directly on upstream IQ, Fourier, or sinogram data).

Although the cardiac model can be configured to simulate conduction blocks, arrhythmias, varying chamber dimensions, contractility, and morphology, it cannot be expected to capture the full anatomical and physiological variability of real patients.
To ensure that downstream AI models still perform well on real data, two main approaches may be used: expanding the simulated data pool to be more diverse, and using real data to fine-tune models trained on synthetic data. Future work should adapt CardioForger to increase the diversity of data that can be generated.

\section{Conclusion}
\label{sec:conclusion}
We present CardioForger, a physics-based cardiac framework including electromechanics and fluid dynamics, together with a differentiable CT, MR, and US generation framework intended for dataset generation. We show that image realism may be improved using unsupervised drifting while maintaining guarantees that the simulated images reflect the underlying anatomical model. In downstream segmentation, synthetic pretraining improves performance on real data, especially when few real training subjects are available.
In addition to simulated 2D, 3D, and 4D imaging data, the underlying model provides dense labels, 4D hemodynamics, and ECG, pressure, volume, and strain curves.

Matched and fully steerable multimodal data generation could be used to explore new learning problems. For example, models could be trained to extract similar embeddings reflecting cardiac function across modalities.
The presented data generation framework may also be useful in the development of digital twin models of the heart, where real imaging data is used to construct and update a model of a patient's heart.

\ifpreprint\else\newpage\fi

{
    \small
    \bibliographystyle{ieeenat_fullname_unsrt}
    \bibliography{references,introduction}
}

\ifpreprint
\setcounter{totalnumber}{4}
\setcounter{topnumber}{4}
\setcounter{dbltopnumber}{3}
\renewcommand{\topfraction}{0.98}
\renewcommand{\dbltopfraction}{0.98}
\renewcommand{\bottomfraction}{0.98}
\def\dblbotfraction{0.98}
\renewcommand{\textfraction}{0.01}
\setlength{\intextsep}{6pt}
\setlength{\floatsep}{6pt}
\def\appendedsupplement{}
\clearpage
\ifdefined\appendedsupplement\else\setcounter{page}{1}\fi %
\maketitlesupplementary
\renewcommand{\thefigure}{S\arabic{figure}}
\renewcommand{\theHfigure}{S\arabic{figure}}
\setcounter{figure}{0}
\renewcommand{\thetable}{S\arabic{table}}
\renewcommand{\theHtable}{S\arabic{table}}
\setcounter{table}{0}

\appendix

\section{Use of Large Language Models}
\label{sec:llm-use}
Large language models (Anthropic Claude Code, OpenAI Codex) assisted with software development and with the preparation of the manuscript.
In software development, they adapted/wrote and tested code for the simulation, rendering, drifting, and evaluation pipelines, in each case from specifications given by the authors. They were also used to profile and optimize solvers and renderers, including implementation of mixed-precision solvers.
In writing, they were used to edit text for clarity and consistency and to standardize/typeset figures.
No language model is a component of the method.
The authors defined the research questions, methods, and experiments, reviewed the code, results, and text, and take full responsibility for the content of the paper.

\section{Numerical Solvers}
\label{sec:solvers}
A partitioned scheme advances electrical activation, active contraction, tissue deformation, and circulation.
\Cref{fig:coupling} shows the exchanges between these stages. \Cref{fig:model-hierarchy} shows an overview of the inputs and outputs to the simulation model. Table ~\ref{tab:solver-settings} shows the configurations used in the numerical solvers.

\begin{figure*}[!tbp]
\centering
\resizebox{\textwidth}{!}{\begin{tikzpicture}[>=Stealth,
  box/.style={fill=boxgrey,rounded corners=2pt,align=center,font=\sffamily\small,minimum height=11mm,text width=25mm,outer sep=0pt},
  labeltext/.style={font=\sffamily\paperArrowText,align=center,inner sep=2pt}]
\node[box] (ep) {Electrical\\Activation};
\node[box,text width=30mm,right=15mm of ep] (active) {Active Tension};
\node[box,text width=35mm,right=18mm of active] (joint) {Mechanics, Circulation,\\and Coarse Flow};
\node[box,right=22mm of joint] (valves) {Valve-Leaflet\\Shells};
\draw[->] (ep) -- node[above,labeltext] {Calcium} (active);
\draw[->] ([yshift=2mm]active.east) -- node[above,labeltext] {Tension} ([yshift=2mm]joint.west);
\draw[->] ([yshift=-2mm]joint.west) -- node[below,labeltext] {Stretch} ([yshift=-2mm]active.east);
\draw[->] ([yshift=2mm]joint.east) -- node[above,labeltext] {Pressure,\\Motion} ([yshift=2mm]valves.west);
\draw[->] ([yshift=-2mm]valves.west) -- node[below,labeltext] {Orifice Area,\\Next Update} ([yshift=-2mm]joint.east);
\draw[->] (joint.north) -- ++(0,4.7mm) -| node[pos=0.25,above,labeltext] {Deformation} (ep.north);
\coordinate (feedback) at ([yshift=6.2mm]ep.north);
\node[draw=black!55,dashed,rounded corners=3pt,inner xsep=4mm,inner ysep=6mm,
  fit=(ep)(active)(joint)(valves)(feedback),label={[labeltext]above:Heart Simulation}] (heart) {};
\node[box,text width=30mm,below=22mm of active] (saved) {Saved Heart and\\Leaflet States};
\node[box,text width=35mm,below=22mm of joint] (flow) {3D Fluid\\Simulation};
\node[box,below=22mm of valves] (replay) {Flow Replay};
\draw[->] (heart.south -| saved.north) -- node[left,labeltext] {After the Heart Simulation} (saved.north);
\draw[->] (saved) -- node[above,labeltext] {Motion and\\Port Flows} (flow);
\draw[->] (flow) -- node[above,labeltext] {Blood Velocity} (replay);
\begin{scope}[on background layer]\node[fill=figgrey,rounded corners=4.3pt,inner sep=6pt,fit=(current bounding box)]{};\end{scope}
\end{tikzpicture}}
\caption{Partitioned solver coupling. The 3D flow is computed afterward and does not feed back.}
\label{fig:coupling}
\end{figure*}
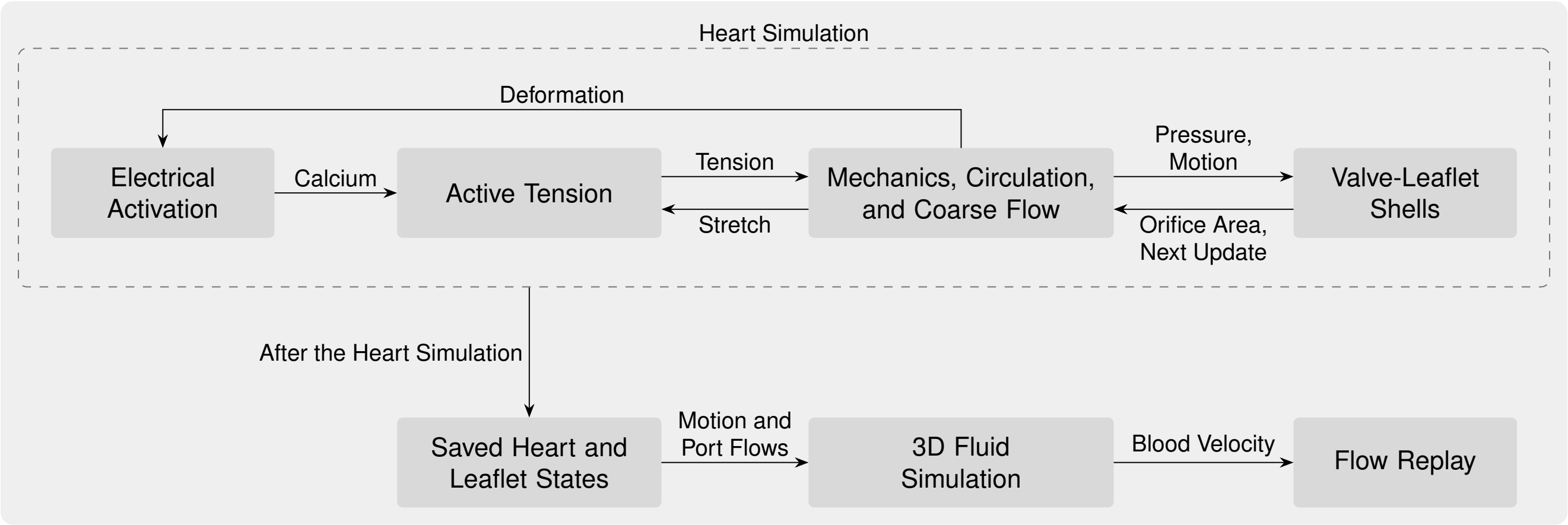

\begin{figure*}[!tbp]
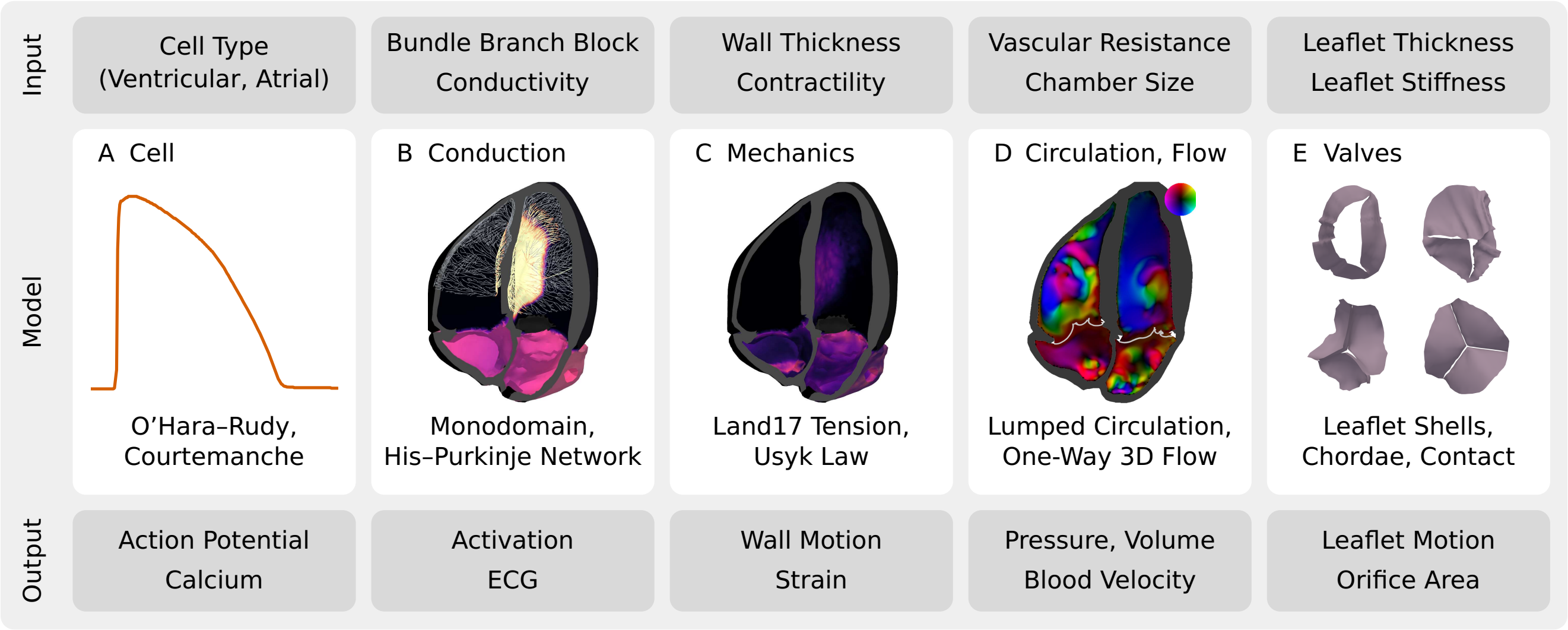

\centering
\figbox{\textwidth}{figures/model-hierarchy.pdf}
\caption{Model hierarchy from cells to blood flow, after Loewe et al.~\cite{loewe_computational_2025}, but with added 3D flow and leaflet shells.}
\label{fig:model-hierarchy}
\end{figure*}

\subsection{Electrical and Mechanical Solvers}
For electrophysiology, the monodomain model is discretized in space using finite elements and integrated in time using Lie operator splitting: cellular reactions are advanced using Rush--Larsen \cite{RushLarsen1978}, while diffusion is advanced using Crank--Nicolson. The resulting linear systems are solved through a custom implementation of the conjugate gradient method with Jacobi preconditioning. The His--Purkinje network is an explicit cable network whose cells use O'Hara--Rudy \cite{oharaSimulationUndiseasedHuman2011} endocardial dynamics, coupled bidirectionally to the myocardium with calibrated electrical coupling. Distal branches are constructed along endocardial shortest paths following Camps et al.~\cite{camps_digital_2024}.

The mechanics are advanced using Newmark integration \cite{Newmark1959}. The resulting nonlinear systems are solved using a custom implementation of inexact Newton iterations, with algebraic multigrid (AMG)-preconditioned~\cite{Vanek1996,Notay2010} biconjugate gradient stabilized method (BiCGSTAB) \cite{VanDerVorst1992} and Eisenstat--Walker forcing \cite{eisenstat_choosing_1996} for the linear systems. Pressure loads follow the moving cavity surfaces, and contact uses moving surface correspondences.

\subsection{Circulation Coupling}
For each mechanics time step, we use an outer Broyden iteration to determine the four chamber pressures and the aortic and mitral flow rates, and the total pulmonary-venous inflow. The resulting trial pressures are then applied to the mechanical mesh.

In each trial, the lumped-parameter circulation model is integrated from the last accepted state while holding the trial pressures and flows fixed. We use the adaptive fifth-order Tsitouras method (Tsit5)~\cite{tsitouras_rungekutta_2011}, whose embedded fourth-order error estimate controls the step size. 

In the left atrium and ventricle, we also solve Laplace's equation with boundary conditions given by the mesh motion and trial flows. We use backward Euler to solve momentum balance equations for the aortic and mitral valves, which then give incompressible flow rates that should match those of the circulation model. Similarly, a linear resistance--inertia balance condition is solved for the pulmonary venous inflow.

The outer iteration then adjusts the four chamber pressures and the three flows until the chamber volumes predicted by the circulation model agree with those computed from the mechanical mesh, and the trial flow rates agree with those from the respective balance equations.
\subsection{Flow Solver}
Blood flow is computed by solving the incompressible Navier--Stokes equations after the electromechanical simulation. It uses the computed wall motion and flow rates. The flow equations are advanced on a staggered Cartesian grid with momentum transport, immersed boundaries, and pressure projection, using a third-order strong-stability-preserving Runge--Kutta method (SSP-RK3) \cite{ShuOsher1988}.
Because blood is incompressible, the net flow through the vessel openings must equal the rate at which the moving walls change the enclosed volume. The small mismatch between the two is removed by adjusting the flows at the openings in proportion to their area.

  \begin{table}[t]
  \centering
  \small
  \caption{Solver settings.}
  \label{tab:solver-settings}
  \begin{tabularx}{\columnwidth}{@{}l>{\raggedright\arraybackslash}X@{}}
  \toprule
  Solver & Settings \\
  \midrule
  Electrical diffusion &
  Crank--Nicolson, $\Delta t=10\,\mu\mathrm{s}$. FP32 Jacobi--CG (recursive-residual \texttt{rtol}$=10^{-7}$,
  \texttt{maxiter}$=32$). FP64 residual check every 10th solve
  (\texttt{rtol}$=10^{-6}$). \\
  Newmark &
  FP64, $\Delta t=1\,\mathrm{ms}$, $\beta=0.3025$, $\gamma=0.6$. \\
  Inexact Newton &
  FP64, \texttt{maxiter}$=4$, \texttt{rtol}$=10^{-8}$.
  Step acceptance check (\texttt{rtol}$=10^{-7}$). \\
  AMG--BiCGSTAB &
  FP64, \texttt{maxiter}$=240$. Eisenstat--Walker choice~2,
  $(\gamma,\alpha,\eta_0)=(0.9,1.5,10^{-1})$,
  $\eta_k\in[10^{-3},10^{-1}]$. AMG uses 2 pre- and 2 post-smoothing
  sweeps per level, with setup reused for up to 8 solves. \\
  Circulation Tsit5 &
  FP64, adaptive step size with PID control $(0.4,0.3,0)$,
  \texttt{rtol}$=10^{-12}$, scaled \texttt{atol}$=10^{-14}$. Includes
  tricuspid and pulmonary valve flow. \\
  Valve flow BE &
  FP64, closed form. $\Delta t=1\,\mathrm{ms}$ for mitral and aortic valves. \\
 Broyden coupling &
  FP64, \texttt{maxiter}$=30$, recomputing Jacobian every $10$ iterations. Backtracking factors
  $\{1,1/2,1/4,1/8\}$. Interface residual
  \texttt{atol}$=10^{-8}\,\mathrm{mL}$ for early exit.
  Step acceptance check (\texttt{atol}$=10^{-7}\,\mathrm{mL}$).
  Momentum residual limit $0.1\,\mathrm{mmHg}$ at both checks. \\
  \bottomrule
  \end{tabularx}
  \end{table}
\subsection{GPU Implementation and State Management}
Torch tensors store simulation state, while custom CUDA kernels and sparse operators execute cellular, mechanical, contact, and coupling calculations.
CuPy and Torch exchange device arrays through DLPack on a shared CUDA stream.
Saved records (for later imaging simulation) hold geometry, electrical states, chamber pressures, and circulation variables.
\Cref{tab:hardware} lists the hardware and software used during development.

\begin{table}[!htbp]
\centering\small
\caption{Hardware and software.}
\label{tab:hardware}
\begin{tabular*}{\columnwidth}{@{\extracolsep{\fill}}ll@{}}
\toprule
Component & Specification \\
\midrule
CPU & AMD Threadripper PRO 9965WX (24 cores) \\
Memory & \SI{192}{GB} \\
GPU & NVIDIA GeForce RTX 5090, \SI{32}{GB} \\
GPU driver & 615.71 \\
OS & Debian 12, Linux 6.1 \\
Python & 3.13 \\
PyTorch & 2.10 \\
CUDA & 12.8 \\
CuPy & 13.6 \\
\bottomrule
\end{tabular*}
\end{table}

\Cref{tab:system-sizes} lists the mesh sizes. Cellular and tissue electrical activity is advanced with a \SI{10}{\micro\second} step, tissue mechanics with a \SI{1}{ms} step, and blood flow with steps of at most \SI{0.25}{ms}. To save storage space compared to saving data at full temporal resolution, data are saved every \SI{2}{ms}, which is enough to simulate downstream imaging. 

\begin{table}[!htbp]
\centering
\caption{Mesh sizes of the reference anatomy. The electrical discretization is stored as sparse operators.}
\label{tab:system-sizes}
\small
\renewcommand{\arraystretch}{1.15}
\setlength{\tabcolsep}{3pt}
\begin{tabular*}{\columnwidth}{@{\extracolsep{\fill}}lrr@{}}
\toprule
\textbf{System} & \textbf{Nodes} & \textbf{Elements} \\
\midrule
Myocardial electrical mesh & 1.4M & --- \\
Conduction network & 73K & 73K edges \\
Solid mechanics & 35K & 130K tets \\
Flow boundary surface & 4.6K & 9.2K triangles \\
\bottomrule
\end{tabular*}
\end{table}
\section{Imaging Models}
\label{sec:imaging-details}

Material fields and velocities are interpolated in time from the states saved every \SI{2}{ms}, from which the US, CT, and MR renderers form images. A list of scanner and tissue parameters that are learnable across renderers is given in \Cref{tab:inputs-full}.
All three renderers are differentiable with respect to these parameters. Gradients are computed with hand-written reverse passes for the main steps: X-ray projection and reconstruction for CT, the magnetization history for MR, and echo formation for US. These passes recompute intermediate values instead of storing them, which keeps memory bounded over a full acquisition. Discrete events, such as whether a surface is visible from the US probe, are held fixed when a gradient is computed.
\begin{table*}[!tbp]
\centering
\caption{Inputs (scanner and tissue parameters) that drifting can change; full version of \Cref{M-tab:inputs}.}
\label{tab:inputs-full}
\small
\renewcommand{\arraystretch}{1.15}
\setlength{\tabcolsep}{3pt}
\begin{tabularx}{\textwidth}{@{}l>{\raggedright\arraybackslash}X>{\raggedright\arraybackslash}X@{}}
\toprule
 & \textbf{Tissue parameters} & \textbf{Scanner parameters} \\
\midrule
US & Scattering amplitude of myocardium, blood, valve and fibrous tissue, and surrounding tissue; interface/skin echo amplitude; speckle density, coarseness, variance and decorrelation of tissue groups; myocardium fiber texture. & Pulse bandwidth, spectral tilt and pulse tail; additional angular blur; receiver noise amplitude and decorrelation; gain and time-gain compensation; dynamic range and compression curve. \\
CT & Attenuation of each tissue class; iodine concentration in the left and right heart; myocardial texture. & Photons per ray; electronic noise; beam filtration, bowtie and heel effect; detector blur; in-plane rotation, zoom and shift. \\
MR & Proton density, $T_1$ and $T_2$ of each tissue class; chemical shift and susceptibility of each tissue class; tissue texture. & Flip angle; receive-coil geometry and shading correction; $B_1$ gradient; off-resonance offset and gradients; receiver noise; in-plane rotation, zoom and shift. \\
\bottomrule
\end{tabularx}
\end{table*}

\subsection{Ultrasound}
\label{sec:imaging-details-us}

\begin{figure*}[!tbp]
\centering
\includegraphics[width=\textwidth]{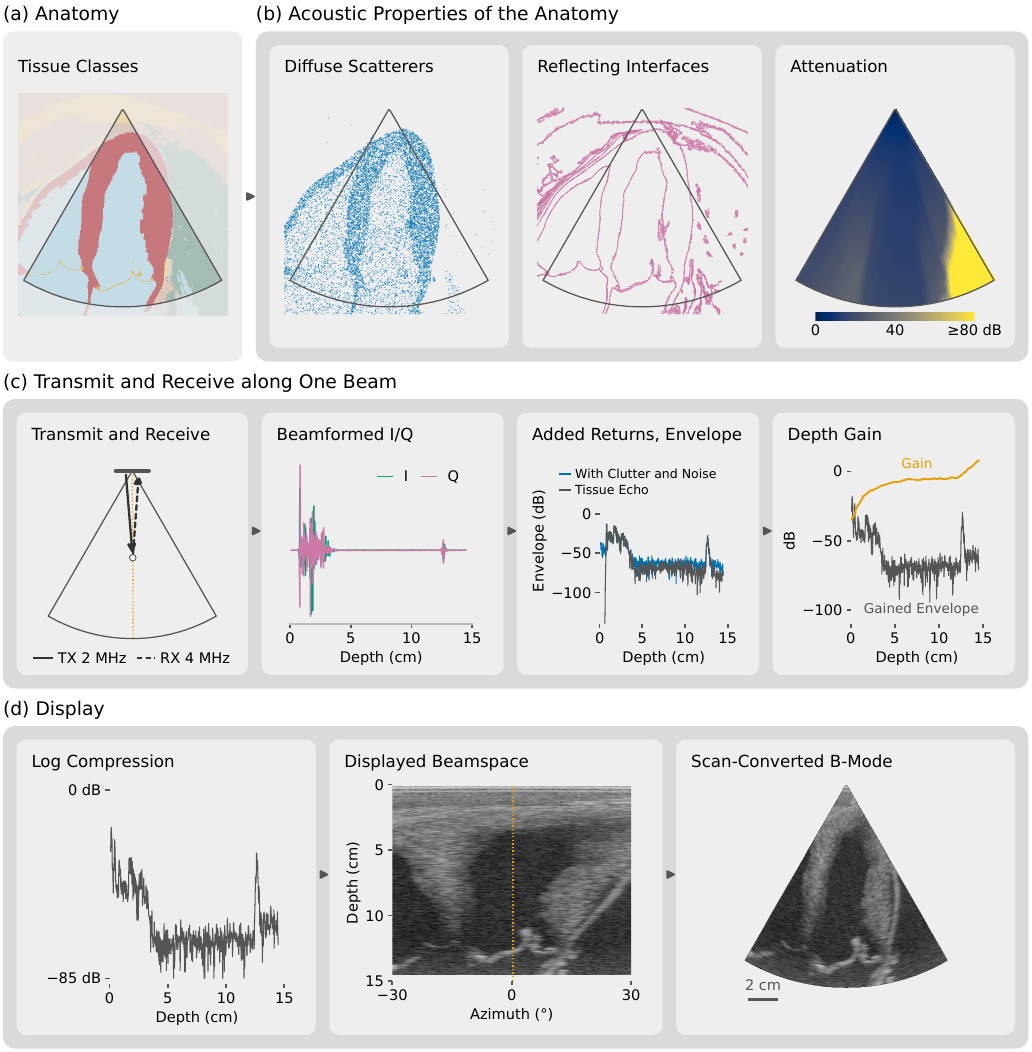}
\caption{US image formation: anatomy, acoustic properties, receive chain, and display.}
\label{fig:us-steps}
\end{figure*}

Ultrasound is synthesized from the moving tissue and blood (\Cref{fig:us-steps}). Each tissue type has a sound speed, density, attenuation, and scattering strength.
Tissue scatterers move with the myocardium and blood scatterers move with the flow field. Fiber-direction-dependent scattering can represent myocardial anisotropy~\cite{yociss_gpu-based_2021}.
Each transmit $m$ is recorded by every receiving element $n$ of the probe, giving one channel signal $r_{m,n}(t)$ per transmit and element. Scatterer $j$ at position $\mathbf{x}_j$ contributes an echo delayed by the travel times $\tau_{m,j}$ from the transmit aperture to the scatterer and $\tau_{j,n}$ from the scatterer to the element. Its amplitude $a_{m,n,j}$ collects the scattering strength and the aperture and path weights, and its shape $h_{m,n,j}$ is the propagated pulse response. With receiver noise $\eta_{m,n}$, the channel signal is
\begin{equation}
 r_{m,n}(t)=\sum_j a_{m,n,j}\,
 h_{m,n,j}(t-\tau_{m,j}-\tau_{j,n})+\eta_{m,n}(t).
\end{equation}
Echoes follow straight transmit and receive paths with a single scattering event, and the second harmonic is generated along the transmit path. Beamformed echoes are combined across transmissions with their phase preserved.

\subsection{Computed Tomography}
\label{sec:imaging-details-ct}

\begin{figure*}[!tbp]
\centering
\includegraphics[width=\textwidth]{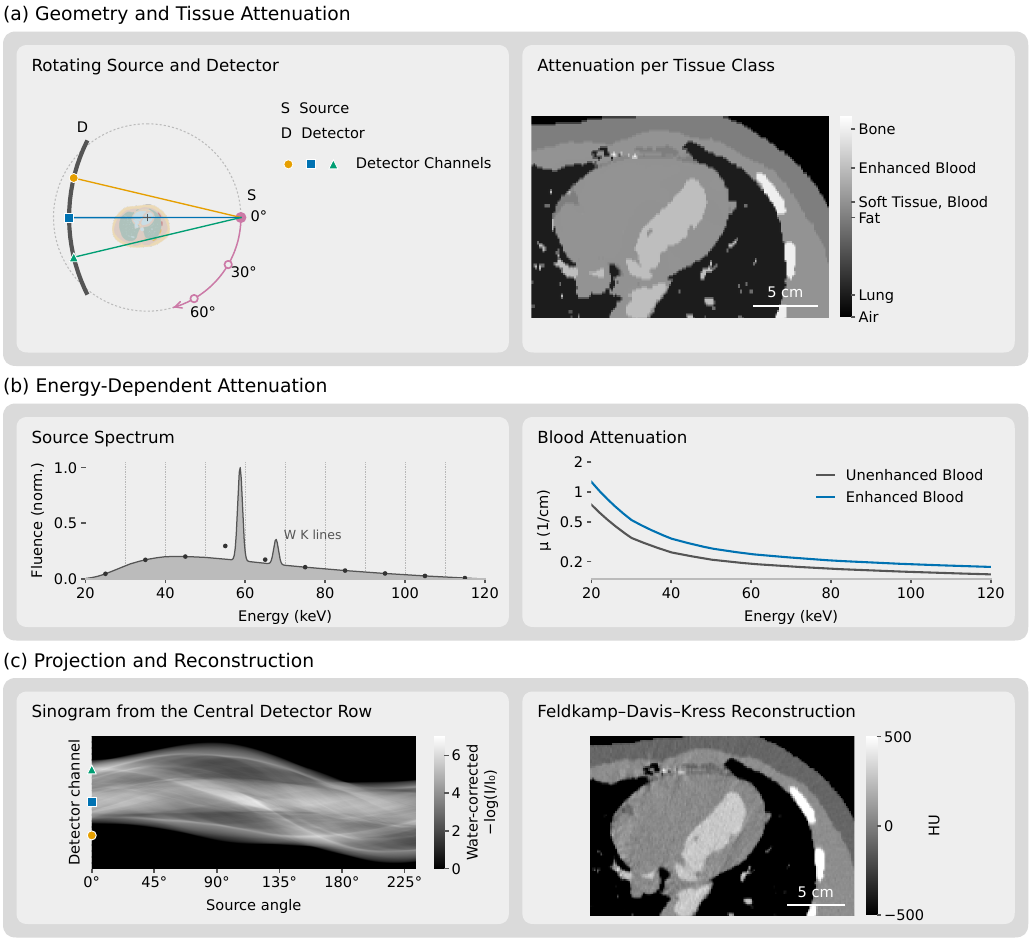}
\caption{CT image formation: geometry, energy-dependent attenuation, projection, and reconstruction.}
\label{fig:ct-steps}
\end{figure*}

CT is synthesized by projecting X-rays through the moving anatomy onto a rotating detector and reconstructing the image from the projections (\Cref{fig:ct-steps}).

The scanner is a cone-beam gantry with two source--detector pairs. Each source is \SI{0.6}{m} from the rotation axis and \SI{1.1}{m} from its detector, which has $640\times256$ elements of \SI{1.6}{mm}. At a rotation time of \SI{0.23}{s}, the simulated scan takes \SI{73}{ms}. Each projection images the heart at its own acquisition time (motion during the scan is part of the image).

Each tissue class has an attenuation value in Hounsfield units (HU). Its dependence on the photon energy $E$ follows that of water, and the excess attenuation of dense tissue follows that of cortical bone~\cite{seltzerXCOMPhotonCrossSections1987}. Iodine (intravenous contrast for cardiac imaging) is added as a concentration, set separately for the left and the right heart. The tube spectrum follows Kramers' law at \SI{120}{kV}, with tungsten characteristic lines and aluminum filtration. A bowtie filter and the heel effect are represented as additional aluminum whose thickness varies across the detector. For detector element $u$ and the ray $L_u$ that reaches it from the source, the expected signal is
\begin{equation}
 \bar{N}(u)=N_0\sum_{E}w_E(u)\exp\Bigl(-\int_{L_u}\mu(\mathbf{x},E)\,dl\Bigr),
\end{equation}
where $N_0$ is the number of photons per ray, $\mu$ is the linear attenuation coefficient, and the weights $w_E(u)$ combine the filtered spectrum with the response of an energy-integrating detector.

Photon noise has the variance of a Poisson distribution with mean $\bar{N}$. It is drawn from a Gaussian with that variance, which keeps the noise differentiable with respect to the photon count. The signal is then blurred across neighboring detector elements, and electronic noise is added. The measured projection is the negative logarithm of the signal relative to a scan without the patient. A water correction rescales it so that a uniform water object reconstructs to a uniform image.

The projections are weighted for the rays that are measured twice, filtered with a ramp filter along the detector rows, and backprojected with the Feldkamp--Davis--Kress (FDK) algorithm~\cite{feldkamp_practical_1984}.

\subsection{Magnetic Resonance Imaging}
\label{sec:imaging-details-mr}

\begin{figure*}[!tbp]
\centering
\includegraphics[width=\textwidth]{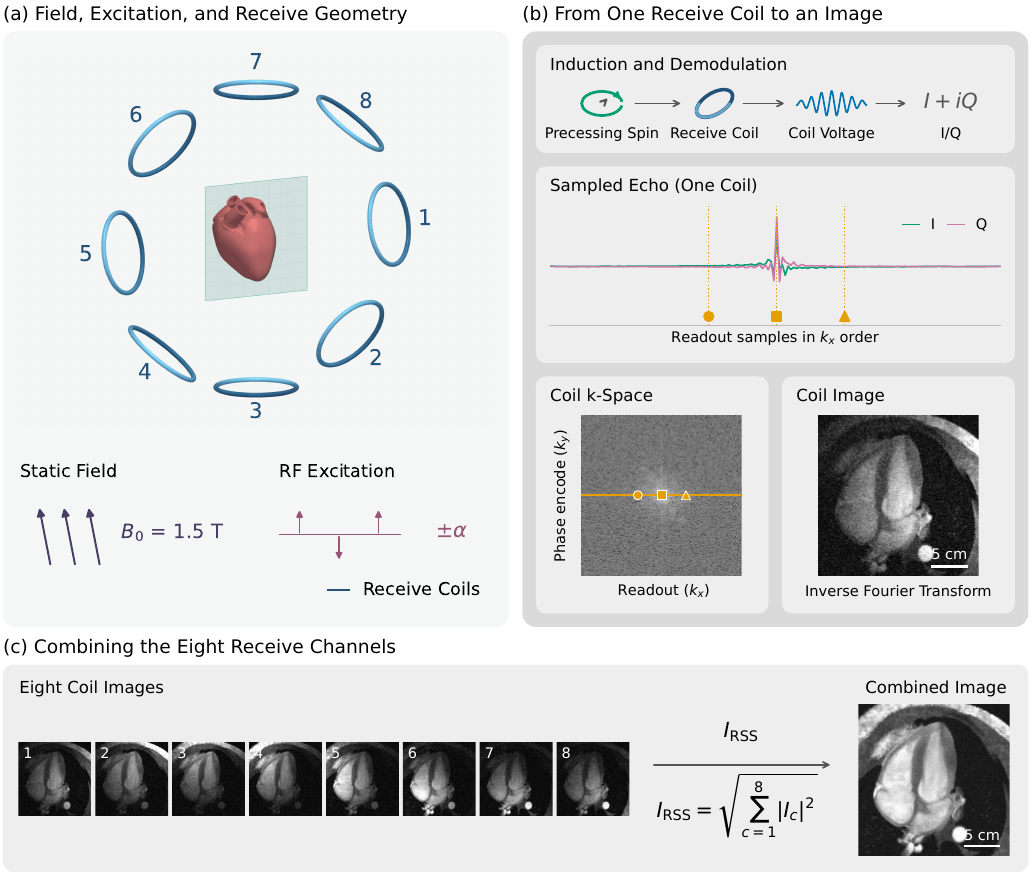}
\caption{MR image formation: coil geometry, readout to k-space, and coil combination.}
\label{fig:mr-acquisition}
\end{figure*}

The MR forward model maps the moving anatomical scene to spatial fields of proton density $\rho$, longitudinal and transverse relaxation times $T_1$ and $T_2$, off-resonance frequency, and velocity. We conduct our experiments at a simulated \SI{1.5}{T}; published tissue-specific relaxation measurements at \SI{1.5}{T} provide reference values for $T_1$ and $T_2$~\cite{debazelaireMRImagingRelaxation2004,staniszT1T2Relaxation2005}. Susceptibility-induced field variations contribute to off-resonance~\cite{salomirFastCalculationMethod2003}. \Cref{fig:mr-acquisition} shows how the scanner excites the spins, records each coil's signal, and combines the coil images.

The cine simulation follows the magnetization through the whole acquisition, pulse by pulse, without resetting it between cine frames. The signal in each frame therefore depends on what the tissue and blood experienced before, as in a real scan.

The sequence is balanced steady-state free precession (bSSFP). Radiofrequency (RF) pulses with alternating flip angles $\pm\alpha$ are applied every \SI{1.6}{ms} (repetition time), and the signal is read out \SI{0.8}{ms} after each pulse (echo time). The flip angle $\alpha$ is \ang{60} before drifting. A slice profile \SI{8}{mm} thick is imposed.

The magnetization $M=(M_x, M_y, M_z)$ is normalized so that its equilibrium value is $(0,0,1)$, and it is carried along with the moving tissue and blood. Each RF pulse rotates it by the flip angle. Between pulses, the transverse part $M_{x,y}$ rotates about the $z$ axis at a rate set by the local off-resonance frequency and the imaging gradients. At the same time it decays with time constant $T_2$, while the longitudinal part $M_z$ recovers towards equilibrium with time constant $T_1$. Over a time step $\Delta t$, this relaxation is
\begin{equation}
 \begin{aligned} M_{x,y}(t+\Delta t)&=e^{-\Delta t/T_2}M_{x,y}(t),\\
 M_z(t+\Delta t)&=1+(M_z(t)-1)e^{-\Delta t/T_1}.\end{aligned}
\end{equation}
Blood that flows into the imaged region has not been excited before, so it enters at equilibrium, $(0,0,1)$. Its signal therefore differs from that of blood that has stayed in the slice, and this inflow effect follows from the simulation without a separate model.

The sequence acquires segments of Cartesian k-space lines over repeated heartbeats. At each echo, the transverse magnetization is weighted by proton density, the slice profile, and receive-coil sensitivity. The idealized receive signal has the form
\begin{equation}
 s_c(\mathbf{k},t)=\int_{\Omega}\rho(\mathbf{x},t)
 [M_x+iM_y](\mathbf{x},t)C_c(\mathbf{x})
 e^{-i2\pi\mathbf{k}\cdot\mathbf{x}}\,d\mathbf{x},
\end{equation}
where $c$ indexes coils and $C_c(\mathbf{x})$ is the receive sensitivity of coil $c$. Each readout fills a k-space line for the corresponding cardiac phase (\Cref{fig:mr-acquisition} b). Coil images are combined by root-sum-of-squares (\Cref{fig:mr-acquisition} c), including receiver noise, off-resonance, and coil shading.

\section{Pose and Plane Sampling}
\label{sec:mr-planning}
\Cref{fig:echo-planning,fig:ct-planning,fig:mr-planning} show standard cardiac views of one simulated anatomy in US, CT, and MR.
The four-chamber plane defines the left-ventricular long axis, and the two- and three-chamber planes are rotated about it.
In each figure, the top row shows a mid-ventricular and a basal short-axis slice with the traces of the long-axis planes (four-chamber, two-chamber, three-chamber), and the bottom row shows the long-axis views.
In \Cref{fig:echo-planning}, the US views are re-sliced from one three-dimensional acquisition, about its apex--mitral axis, which causes the sector to be rotated and undefined at the apex. The CT volume is reformatted on the MR planes.
\begin{figure}[!tbp]
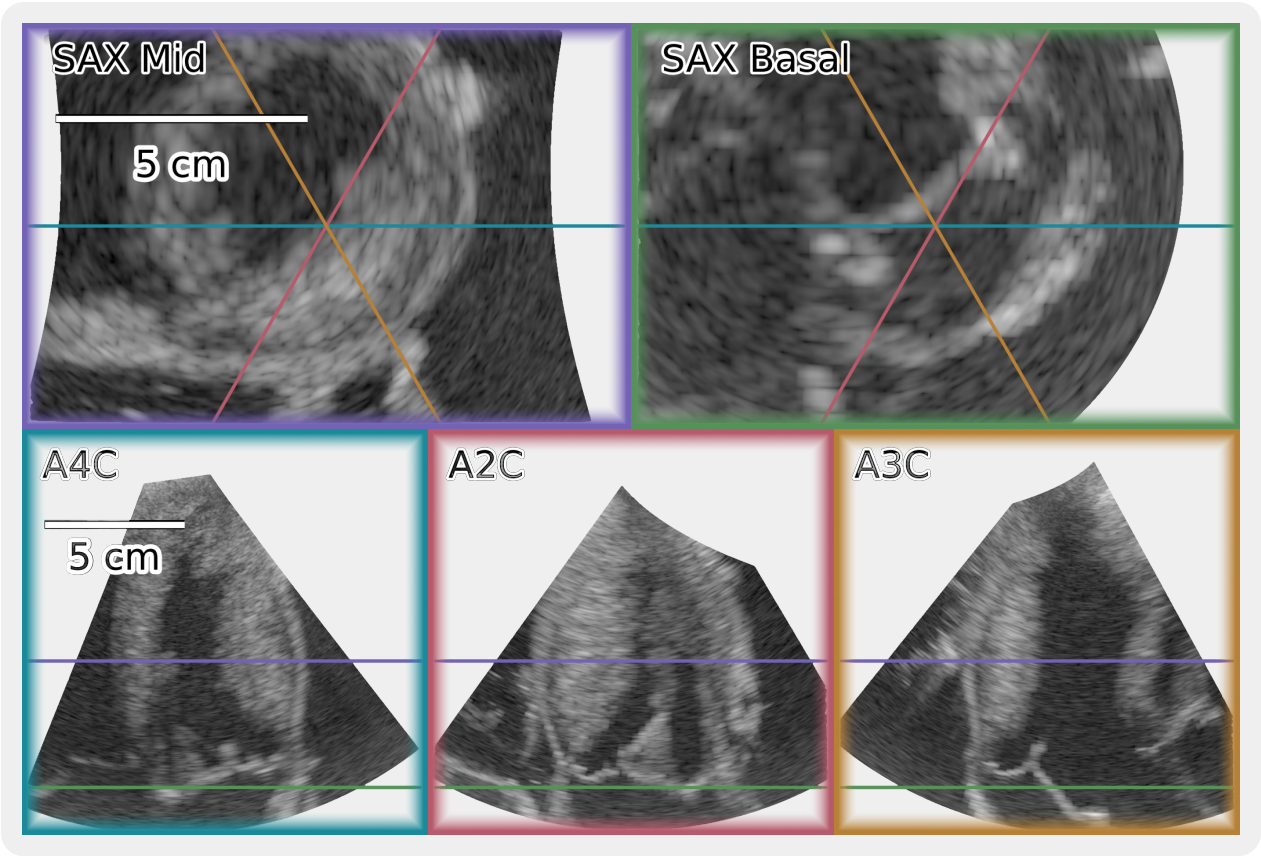

\centering
\figbox{\columnwidth}{figures/echo-planning.pdf}
\caption{Reformats of one 3D US volume.}
\label{fig:echo-planning}
\end{figure}

\begin{figure}[!tbp]
\centering
\figbox{\columnwidth}{figures/ct-planning.pdf}
\caption{Cardiac CT reformats on the planes of \Cref{fig:mr-planning}.}
\label{fig:ct-planning}
\end{figure}

\begin{figure}[!tbp]
\centering
\figbox{\columnwidth}{figures/mr-planning.pdf}
\caption{Cardiac MR views.}
\label{fig:mr-planning}
\end{figure}

\section{Drifting Experiments}
\label{sec:drifting-details}
Drifting experiments use one generator $f_\theta$ (a multilayer perceptron whose only input is a Gaussian latent vector, except for US where the sector depth and width are also included) per modality, the Muon optimizer~\cite{jordan_muon_2024} for weights and AdamW for biases, frozen image encoders, and fixed anatomy and motion. \Cref{tab:inputs-full} lists the inputs that drifting can change for each modality.

\subsection{Parameter Recovery}
\label{sec:drifting-point}
The generated-target experiments render the target from known settings, with the same anatomy as the initial render. Each experiment recovers four to six settings together: the in-plane angle for CT and MR; additional angular blur, receiver noise, and the scattering amplitudes of myocardium and blood for US; zoom, left-heart iodine concentration, and photons per ray for CT; and zoom, myocardial $T_1$ and $T_2$, proton density, and receiver noise for MR. All 14 recovered values lie within 2.4\% of their targets; the largest deviation is the myocardial $T_1$ (\SI{805}{ms} against a target of \SI{824}{ms}). \Cref{fig:drifting-point-us} shows the three US views.

\begin{figure}[!tbp]
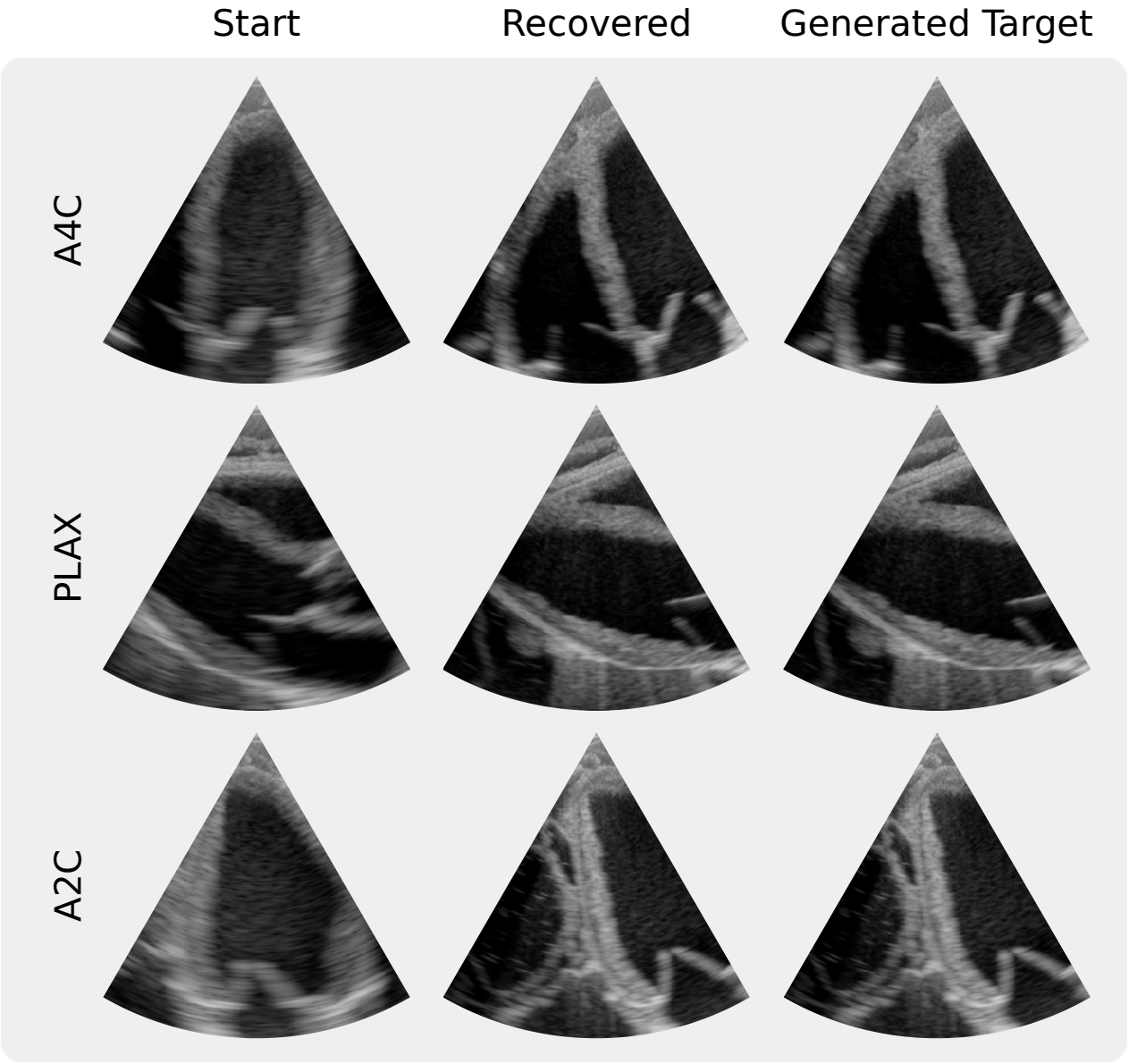

\centering
\figcards{\columnwidth}{figures/drifting-point-us.pdf}{241.2}{227.27}{0/1/241.2/11/0/0,0/11/241.2/227.27/0/13.11}{-4.19/11.04/245.39/233.57}
\caption{US generated-target recovery across three views.}
\label{fig:drifting-point-us}
\end{figure}

\subsection{Recovering Parameter Distributions}
\label{sec:drifting-distribution}
The distribution experiments start from a point model (initializing $f_\theta$ as a residual net that can adjust the default settings). Targets are independent truncated Gaussians, and the generator is unconstrained so it may produce values outside the target interval. \Cref{fig:distribution-recovery} shows the recovered distributions and the correlations between parameters for each modality. All four US standard deviations are within 4.2\% of the target.

In the two-mode US experiment (\Cref{fig:distribution-recovery}, bottom right), the target is an equal-weight mixture of two truncated Gaussians over the four parameters.  Some samples lie between the modes, against none for the target, indicating recovery is partial. 

\begin{figure*}[!tbp]
\centering
\setlength{\groupw}{0.455\textwidth}\setlength{\cardw}{\dimexpr\groupw-8pt\relax}
\newcommand{\distleft}{\begin{minipage}[t]{\groupw}\vspace{0pt}\centering
\figgroup{US}{\includegraphics[width=\dimexpr\cardw-8pt\relax]{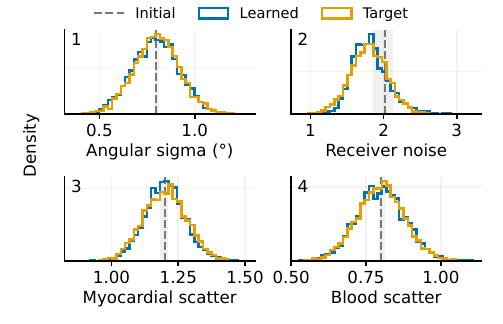}\par\vspace{3pt}
\includegraphics[width=\dimexpr\cardw-8pt\relax]{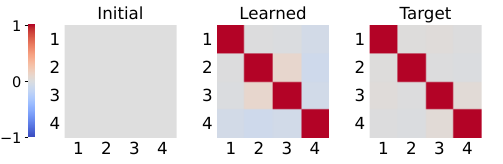}}\par\vspace{5pt}
\figgroup{CT}{\includegraphics[width=\dimexpr\cardw-8pt\relax]{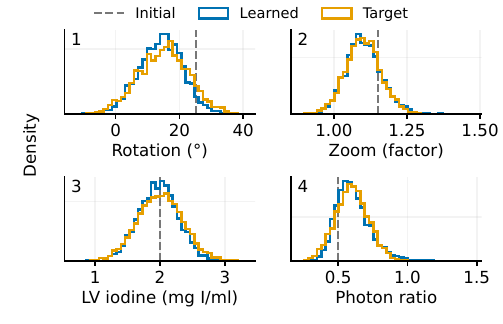}\par\vspace{3pt}
\includegraphics[width=\dimexpr\cardw-8pt\relax]{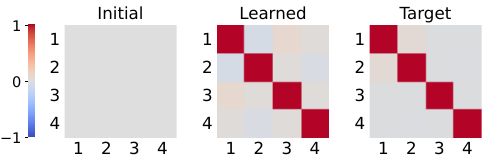}}
\end{minipage}}%
\newcommand{\distright}{\begin{minipage}[t]{\groupw}\vspace{0pt}\centering
\figgroup{MR}{\includegraphics[width=\dimexpr\cardw-8pt\relax]{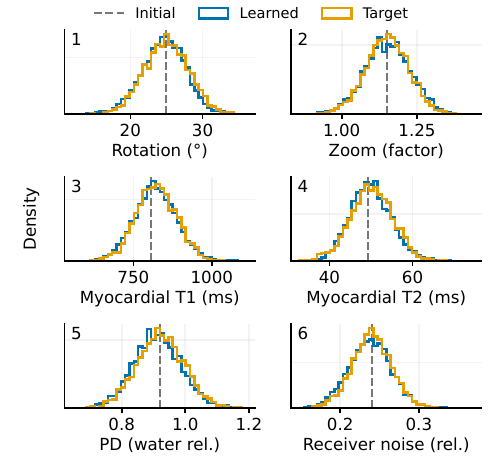}\par\vspace{3pt}
\includegraphics[width=\dimexpr\cardw-8pt\relax]{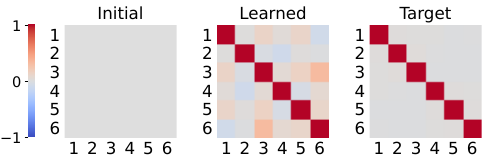}}\par\vspace{5pt}
\figgroup{US, Two-Mode Target}{\vspace{0.5\groupextra}\includegraphics[width=\dimexpr\cardw-8pt\relax]{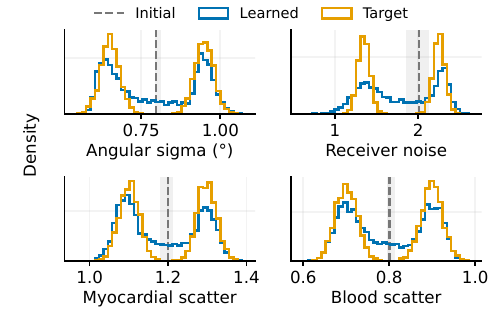}\par\vspace{0.5\groupextra}}
\end{minipage}}%
\setlength{\groupextra}{0pt}\sbox{\distboxa}{\distleft}\sbox{\distboxb}{\distright}%
\setlength{\groupextra}{\dimexpr\ht\distboxa+\dp\distboxa-\ht\distboxb-\dp\distboxb\relax}%
\distleft\hspace{6pt}\distright
\caption{Distribution recovery. Blue: learned; orange: target; gray: initial. The numbers in the histograms index the rows and columns of the correlation matrices.}
\label{fig:distribution-recovery}
\end{figure*}

    \subsection{Drifting on Real Images}
\label{sec:drifting-real}
The targets are unpaired real EchoXFlow (US), MVAA (CT), and M\&Ms-2 (MR) images, and drifting runs for 600 updates. The parameter network $f_\theta$ is optimized using the Muon optimizer at learning rate 0.01, with anatomy fixed. Drifting compares acquisitions: frames for 2D US, cines for MR, and volumes for CT and 3D US. Each update renders 4 samples from the parameter network as generated negatives and compares them with 64 distinct real positives from the training set. For diagnostics, we compare feature distributions using squared maximum mean discrepancy (MMD) on held-out real data, computed separately for each feature output. %

\section{Training Protocols}
\label{sec:training-details}
We detail our feature-encoder pretraining, drifting, synthetic pretraining, and real-data training.

\subsection{Drifting Feature Extractors}
\label{sec:feature-extractors}
Drifting compares generated and real images in the feature space of a frozen encoder. Because we were unable to locate open-weight feature extractors for 2D log-compressed US in beamspace, or 3D US, we trained masked autoencoders from scratch, following the training recipe in the original drifting publication~\cite{dengGenerativeModelingDrifting2026}. We used published pretrained foundation models for CT and MR~\cite{veenboerTAPCT3DTaskAgnostic2025, fuDevelopmentValidationVersatile2026}.

\subsubsection{2D US Encoder}
A width-320 convolutional masked autoencoder (MAE), fine-tuned on auxiliary tasks following~\cite{dengGenerativeModelingDrifting2026}. Inputs are native beamspace images of $256\times128$ (depth by lateral), resized with antialiasing. The residual encoder uses $8\times8$ patches and $[3,4,6,3]$ basic blocks over four scales (grids $32\times16$ to $4\times2$); the U-Net decoder uses bilinear upsampling and skip connections. Masking zeros $2\times2$-patch regions ($16\times16$ pixels) with probability 0.5, and L1 reconstruction covers all pixels. Training uses 400 examinations (folds 0--2) and validation 133 (fold 3). Fine-tuning starts from the EMA model after 1,000 reconstruction epochs and runs 30 epochs with AdamW at $5\times10^{-4}$ and batch size 128.

Auxiliary targets are soft view labels (A2C, A3C, A4C, PLAX, PSAX, Other)~\cite{naidoo_robust_2026, vukadinovic_echoprime_2024}, sector width and near/far depth, probe rotation~\cite{stenhede_echo-posed_2026}, examination identity (400 classes), and ECG phase as sine and cosine. Drifting uses the multiscale feature maps and their spatial statistics.

\subsubsection{3D US Encoder}
EchoXFlow volume recordings are split by patient into training (folds 0--2) and validation (fold 3). Inputs are grayscale radius--azimuth--elevation volumes of $256\times64\times64$, downsampled with a Gaussian prefilter and trilinear sampling. Each acquisition keeps its own physical coverage, so voxel spacing varies.

A 17M-parameter MAE transformer uses $16\times8\times8$ patches and masks 75\%. The encoder has eight blocks (width 384, six heads), the decoder four (width 192, six heads), and L1 reconstruction covers all voxels. Training uses AdamW ($2\times10^{-4}$, betas $(0.9,0.95)$, weight decay 0.05, clipping at 1), ten warmup epochs, cosine decay to 10\%, and batch size 32 for 200 epochs. The checkpoint with the lowest validation L1 is used.

\subsubsection{CT and MR Feature Adapters}
Frozen 2D TAP-CT~\cite{veenboerTAPCT3DTaskAgnostic2025} base backbone on $224\times224$ bilinear resamples, clipped to $[-1008,822]$\,HU and normalized as $(x+86.81)/322.63$. Features are the last-layer spatial and class tokens, plus blocks 3, 6, 9, and 12, global and $2\times2$ local means and standard deviations.

Pretrained CineMA~\cite{fuDevelopmentValidationVersatile2026} four-chamber encoder, on $256\times256$ frames. Features are the class token, the convolutional skip maps, and the fused patch features, pooled to $4\times4$. Unlike the official implementation, the intensity normalization is fixed to that of the initial simulated scan during drifting, so intensity changes are preserved.

\subsection{Downstream Tasks}
\Cref{tab:data-synthetic,tab:data-real} give the data sizes per task. Segmentation uses nnU-Net v2~\cite{isenseeNnUNetSelfconfiguringMethod2021} with its default preprocessing, augmentation, loss, optimizer, and checkpoint selection, except as follows. Synthetic pretraining runs 100 epochs of 250 updates. Fine-tuning transfers encoder and decoder weights, resets the segmentation heads, and restarts the optimizer and schedule. Scratch models use the same number of real-data epochs unless stated. 3D US is segmented in beamspace; rotations are off and mirroring uses only the angular axes.
\label{sec:downstream-training}
\label{sec:nnunet}
\begin{table}[!htbp]
\centering\small\setlength{\tabcolsep}{3pt}
\caption{Synthetic training data per task.}
\label{tab:data-synthetic}
\begin{tabular*}{\columnwidth}{@{\extracolsep{\fill}}llrrr@{}}
\toprule
Task & Unit & Train & Val & Test\\
\midrule
2D US segmentation & frames & 4,152 & 468 & --\\
3D US segmentation & volumes & 2,351 & 300 & --\\
Tissue Doppler & cines & 447 & 129 & --\\
US tracking & cines & 453 & 61 & --\\
CT mitral valve & volumes & 310 & -- & --\\
MR segmentation & frames & 9,450 & 4,500 & --\\
MR tracking & cines & 454 & 27 & --\\
\bottomrule
\end{tabular*}
\end{table}
\begin{table}[!htbp]
\centering\small\setlength{\tabcolsep}{2pt}
\caption{Real data per task; ranges are per fold, and 3D US and tissue Doppler train/val sizes are approximate.}
\label{tab:data-real}
\begin{tabular*}{\columnwidth}{@{\extracolsep{\fill}}lllrrr@{}}
\toprule
Task & Dataset & Unit & Train & Val & Test\\
\midrule
2D US seg. & CAMUS & frames & 1,600 & 200 & 200\\
3D US seg. & EchoXFlow & volumes & 1,750 & 370 & 520\\
Tissue Doppler & EchoXFlow & cines & 300--330 & 45 & 63--102\\
US tracking & EchoXFlow & cines & 461 & 182 & 179\\
CT valve & MVAA & volumes & 13--14 & 13--14 & --\\
MR seg. & M\&Ms-2 & frames & 320 & 80 & 160\\
MR tracking & M\&Ms-2 & cines & -- & -- & 30\\
\bottomrule
\end{tabular*}
\end{table}

\subsubsection{2D US Segmentation}
The official split has 400 training, 50 validation, and 50 test patients, each with A2C and A4C at ED and ES. Synthetic frames come from three heart variants. Labels are the LV cavity, LV myocardium, and LA blood, masked to the sector. Each training stage runs 100 epochs.

\subsubsection{3D US Segmentation}
108 examinations of native $256\times64\times64$ beamspace volumes; examinations stitched from several beats are excluded. The target is the closed LV endocardial cavity. Five-fold cross-validation holds out a fifth of the examinations for testing and trains on the rest; the zero-shot model is evaluated on all examinations. Real-data training runs 50 epochs.

\subsubsection{Tissue Doppler Estimation}
Tissue Doppler estimation uses U-Mamba~\cite{maUMambaEnhancingLongrange2024}, the best-performing network in the EchoXFlow benchmark~\cite{stenhedeEchoXFlowBeamspaceEchocardiography2026}, with the architecture, input format, and loss of that benchmark, except as follows.

\paragraph{Synthetic pretraining.} Validation holds out LBBB and enlarged-LA cases. Targets cover myocardium, papillary muscles, trabeculae, leaflets, and chordae. The Muon optimizer is used at learning rate 0.0037 without weight decay, batch size one with four-step accumulation; the checkpoint after 45 epochs initializes fine-tuning and gives the zero-shot result.

\paragraph{Real evaluation.} The five folds of the benchmark are used, each with checkpoint selection on a separate 12.5\% examination subset of the remaining data. Real training uses batch size 4, at most 25 epochs, and early stopping with patience 3, for both pretrained and scratch models. Errors are averaged per examination, then per fold, then over folds.

\subsubsection{US Tracking}
Folds 0--2 are used for training, fold 4 for validation. EchoTracker2 is trained from scratch on 48-frame windows with 32 queries, L1 loss on eligible points, AdamW (weight decay $10^{-6}$, clipping at 5), batch size one. Synthetic pretraining runs 30,000 updates at $5\times10^{-5}$; fine-tuning runs 5,000 and scratch training 35,000 updates at $10^{-5}$.

\subsubsection{Mitral-Valve CT Segmentation}
Synthetic pretraining starts from random weights; synthetic labels include the mitral and aortic valves, but real fine-tuning supervises the mitral valve only. The real MVAA data form two fixed folds. One case used for drifting is excluded. Pretraining (100 epochs) plus fine-tuning (50) is compared with 150 epochs from scratch. Probabilities are thresholded at 0.05 and the largest component is kept.

\subsubsection{MR Segmentation}
We use the first 160 subjects from the M\&Ms-2 dataset for training, 161--200 for validation, and 281--360 for testing, with ED and ES frames, LV cavity, LV myocardium, and RV labels, and a central \SI{280}{mm} field of view. Real-data training runs 100 epochs.

\subsubsection{MR Tracking}
Synthetic cines are all variants of one reference anatomy. Labels are eight bands of 30 persistent points on the inner and outer boundaries of LV, RV, LA, and RA. Released EchoTracker2, CoTracker3, and BootsTAPIR weights are fully fine-tuned for ten epochs (batch size one, four queries per band), without real training data, and the final checkpoint is evaluated.

Augmentation applies one affine per cine and its tracks: rotation $\pm180$\si{\degree}, isotropic scale $[0.75,1.30]$, per-axis scale $[0.85,1.15]$, shear $\pm0.12$, translation up to 8\%, and axis flips ($p=0.5$). Clips have at least eight frames, stride two ($p=0.25$), and reversal ($p=0.5$). Photometric ranges are gain $[0.65,1.45]$, contrast $[0.65,1.50]$, gamma $[0.65,1.55]$, smooth log-bias $\pm0.25$, and temporal log-gain $\pm0.10$, with noise ($p=0.8$), blur (0.3), reduced resolution (0.25), and ghosting (0.15). Validation and evaluation are not augmented.

All models use AdamW at $10^{-5}$ (weight decay $10^{-6}$, clipping at 5), a 100-update warmup, and linear decay to zero, each with its own loss: EchoTracker2 absolute coordinate error excluding the query frame; CoTracker3 (offline, window 60) sequence L1 on visible tracks plus visibility and confidence losses; BootsTAPIR Huber position, occlusion, and expected-distance losses on final and intermediate tracks.

The real reference has 30 cines with inner, outer, and basal points, ED first, at a fixed \SI{280}{mm} field of view and $256\times256$, with one 99.5th-percentile intensity scale per cine. Queries are given at ED, and errors over the remaining frames are averaged per cine.

\section{Downstream Results}
\label{sec:downstream-training-curves}
\Cref{fig:downstream-loss-curves} shows the validation curves of the models behind \Cref{M-tab:downstream-tasks}. As expected, models pretrained on synthetic data perform better, especially in the early parts of real-data training. %

\begin{figure*}[!tbp]
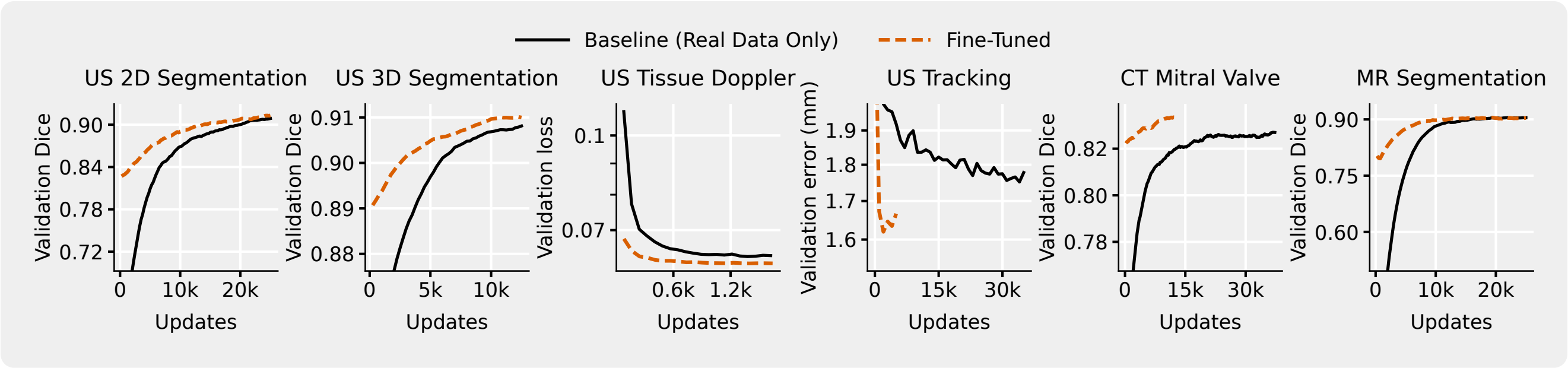

\centering
\figbox{\textwidth}{figures/downstream-validation-curves.pdf}
\caption{Validation curves, from scratch (black) and fine-tuned (dashed orange).}
\label{fig:downstream-loss-curves}
\end{figure*}

\section{Plausibility of Simulated ECGs}
\label{sec:ecg-validation}

To assess whether CardioForger produces physiologically plausible ECG responses to changes in cardiac anatomy and electrical conduction, we show five variants of the default heart: increased and reduced LV wall thickness, LA enlargement, and left and right bundle branch blocks (LBBB and RBBB). We compute their ECGs using the framework's physics-based forward model and compare them with the default configuration in \Cref{fig:ecg-shape}. 

Increasing LV wall thickness increases the R-wave amplitude (\Cref{fig:ecg-shape}~b), whereas reducing wall thickness decreases it (\Cref{fig:ecg-shape}~c), consistent with clinical observations of higher QRS voltages in patients with increased LV mass~\cite{hancock_ahaaccfhrs_2009}. LA enlargement produces a broader, notched P wave (\Cref{fig:ecg-shape}~d), resembling the clinical pattern known as \textit{P mitrale}, which is classically associated with LA enlargement~\cite{hancock_ahaaccfhrs_2009}.

The conduction variants likewise exhibit the expected widening of the QRS complex ($\geq$120 ms) and characteristic changes in waveform shape. LBBB produces predominantly negative QRS complexes in V1 and broad, notched positive deflections in lateral leads (\Cref{fig:ecg-shape}~e), whereas RBBB produces a characteristic double-peaked positive complex in V1 and broad negative terminal deflections in lateral leads (\Cref{fig:ecg-shape}~f). These patterns are consistent with established clinical ECG criteria~\cite{surawicz_ahaaccfhrs_2009}. Together, these results illustrate physiologically plausible ECG responses to changes in cardiac anatomy and electrical conduction. Nonetheless, we advise further detailed validation if CardioForger is used for new variations.

\begin{figure}[ht]
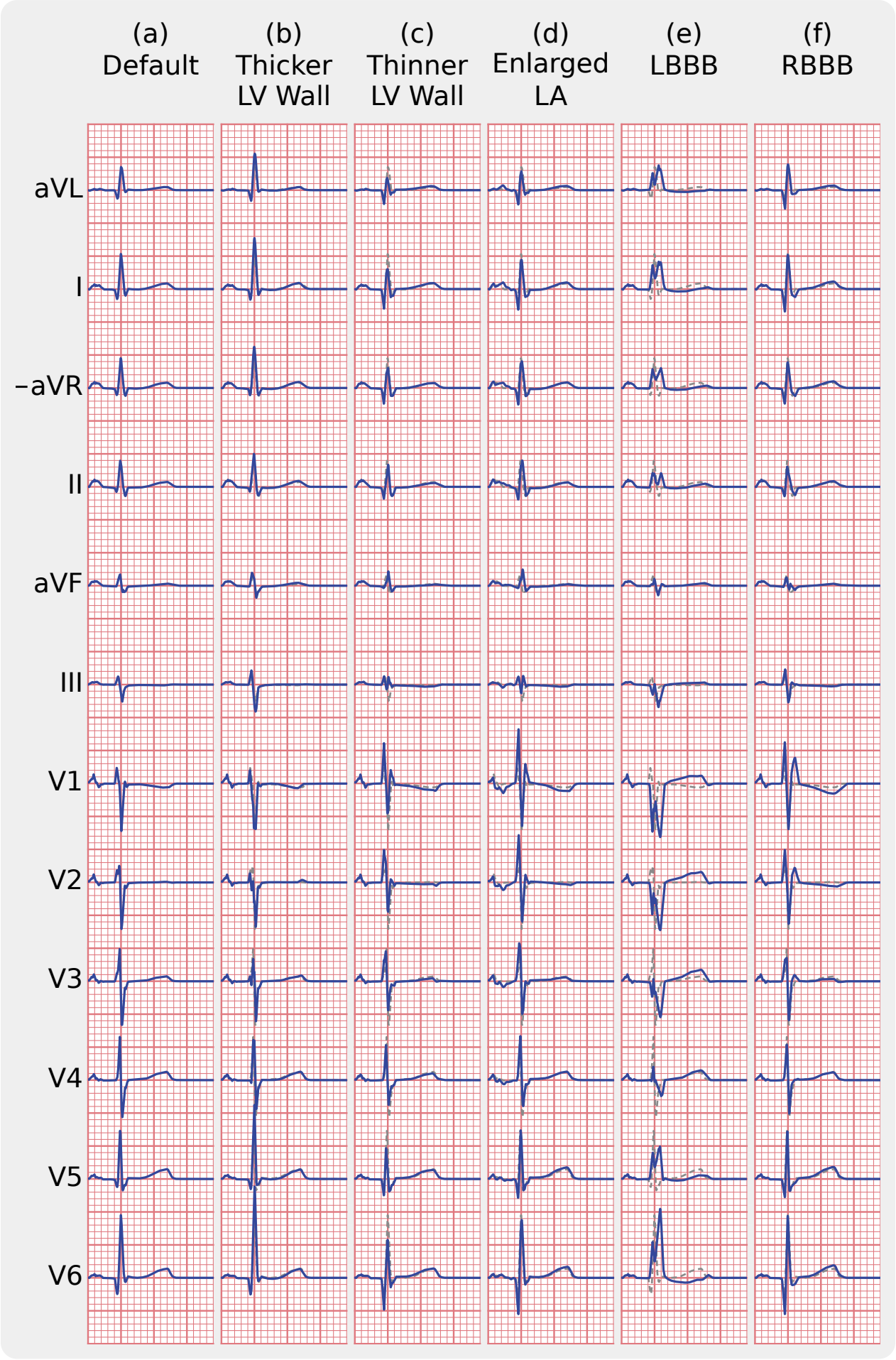

\centering
\figbox{\columnwidth}{figures/ecg-shape-variants.pdf}
\caption{Simulated 12-lead ECG for anatomical and conduction variants; dashed: default.}
\label{fig:ecg-shape}
\end{figure}
\clearpage
\ifdefined\appendedsupplement\else
{\small\bibliographystyle{ieeenat_fullname_unsrt}\bibliography{references,introduction}}
\fi

\fi

\end{document}